\pdfoutput=1
\documentclass[12pt]{article}
\usepackage[margin=1in]{geometry}
\usepackage{amsmath}
\usepackage{graphicx}
\usepackage{enumerate}
\usepackage{natbib}
\usepackage{amsthm,mathtools,amsfonts,amssymb}
\usepackage{booktabs}
\usepackage{subcaption}
\usepackage{amsbsy}
\usepackage{parskip}
\usepackage{setspace}
\usepackage{url}
\usepackage[utf8]{inputenc}
\usepackage[english]{babel}
\usepackage{float}
\usepackage{multirow}
\usepackage[ruled,vlined,linesnumbered,resetcount,algosection]{algorithm2e}
\usepackage{array}
\usepackage{algpseudocode}
\usepackage{adjustbox}
\usepackage{xcolor}
\RequirePackage[OT1]{fontenc}
\RequirePackage{bm,hyperref}
\hypersetup{hidelinks}
\usepackage{placeins}
\usepackage{tikz}
\usetikzlibrary{arrows.meta,positioning,calc,shapes.geometric,shapes.misc,shapes.symbols,decorations.pathreplacing,backgrounds}

\definecolor{Func}{HTML}{2D6A4F}  \definecolor{FuncL}{HTML}{52B788}  \definecolor{FuncFill}{HTML}{E9F5EE}
\definecolor{Vec}{HTML}{C9781A}   \definecolor{VecL}{HTML}{E09F3E}   \definecolor{VecFill}{HTML}{FCF1E2}
\definecolor{Lat}{HTML}{3F37C9}   \definecolor{LatL}{HTML}{7B76E0}   \definecolor{LatFill}{HTML}{ECEBFB}
\definecolor{Tun}{HTML}{B5179E}   \definecolor{TunL}{HTML}{DE6FCC}   \definecolor{TunFill}{HTML}{FBE8F7}
\definecolor{Slate}{HTML}{495057} \definecolor{SlateFill}{HTML}{F1F3F5}

\tikzset{
  flow/.style={-{Latex[length=3.2mm,width=2.4mm]},line width=1.25pt},
  sq/.style={rectangle,rounded corners=1.6mm,minimum size=11.5mm,inner sep=0pt,font=\Large,line width=.8pt},
  fsq/.style={sq,draw=Func,fill=FuncL!70},
  vsq/.style={sq,draw=Vec,fill=VecL!75},
  lsq/.style={sq,draw=Lat,fill=LatL!60},
  tsq/.style={sq,minimum size=10mm,font=\large,draw=Tun,fill=TunL!60},
  pill/.style={rounded rectangle,line width=1.2pt},
  hex/.style={draw=Slate,fill=SlateFill,line width=1.3pt,rounded corners=1.5mm},
  lab/.style={font=\Large,align=center},
  mlab/.style={font=\LARGE,align=center},
  slab/.style={font=\large,align=center},
  tlab/.style={font=\LARGE\bfseries,align=center}
}
\newcommand{\hdotsat}[3]{\foreach \d in {-0.22,0,0.22}{\fill[#3] ($(#1,#2)+(\d,0)$) circle (2pt);}}

\newcommand{\hpcamk}[3]{\foreach \p in {#1}{\node[circle,fill=#2,draw=#3,line width=.8pt,inner sep=0pt,minimum size=3.6pt] at \p {};}}
\newcommand{\inputcurves}[3]{%
  \draw[#1,line width=1.35pt,smooth] plot coordinates
    {(-1.15,1.80)(-.77,1.85)(-.39,2.32)(-.01,1.75)(.37,2.48)(.75,2.05)(1.15,1.85)};
  \hpcamk{(-1.15,1.80),(-.77,1.85),(-.39,2.32),(-.01,1.75),(.37,2.48),(.75,2.05),(1.15,1.85)}{#2}{#3}
  \draw[#1,line width=1.35pt,smooth] plot coordinates
    {(-1.15,.52)(-.77,.90)(-.39,.52)(-.01,1.22)(.37,.60)(.75,1.02)(1.15,.56)};
  \hpcamk{(-1.15,.52),(-.77,.90),(-.39,.52),(-.01,1.22),(.37,.60),(.75,1.02),(1.15,.56)}{#2}{#3}
  \foreach \yy in {-.28,-.48,-.68}{\node[circle,fill=#3,inner sep=0pt,minimum size=2.9pt] at (0,\yy) {};}
  \draw[#1,line width=1.35pt,smooth] plot coordinates
    {(-1.15,-2.15)(-.77,-2.08)(-.39,-1.55)(-.01,-2.02)(.37,-1.46)(.75,-1.82)(1.15,-2.02)};
  \hpcamk{(-1.15,-2.15),(-.77,-2.08),(-.39,-1.55),(-.01,-2.02),(.37,-1.46),(.75,-1.82),(1.15,-2.02)}{#2}{#3}}
\newcommand{\loadingcurves}[3]{%
  \draw[#1!45,dashed,line width=.5pt] (-1.25,.62) -- (1.25,.62);
  \draw[#1!45,dashed,line width=.5pt] (-1.25,-2.02) -- (1.25,-2.02);
  \draw[#1,line width=1.35pt,smooth] plot coordinates
    {(-1.15,1.80)(-.77,1.85)(-.39,2.32)(-.01,1.75)(.37,2.48)(.75,2.05)(1.15,1.85)};
  \hpcamk{(-1.15,1.80),(-.77,1.85),(-.39,2.32),(-.01,1.75),(.37,2.48),(.75,2.05),(1.15,1.85)}{#2}{#3}
  \draw[#1,line width=1.35pt,smooth] plot coordinates
    {(-1.15,.52)(-.77,.90)(-.39,.52)(-.01,1.22)(.37,.62)};
  \draw[#1,line width=1.35pt] (.37,.62) -- (1.15,.62);
  \hpcamk{(-1.15,.52),(-.77,.90),(-.39,.52),(-.01,1.22),(.37,.62),(.75,.62),(1.15,.62)}{#2}{#3}
  \foreach \yy in {-.28,-.48,-.68}{\node[circle,fill=#3,inner sep=0pt,minimum size=2.9pt] at (0,\yy) {};}
  \draw[#1,line width=1.35pt] (-1.15,-2.02) -- (-.39,-2.02);
  \draw[#1,line width=1.35pt,smooth] plot coordinates
    {(-.39,-2.02)(-.01,-1.62)(.37,-1.46)(.75,-1.82)(1.15,-2.02)};
  \hpcamk{(-1.15,-2.02),(-.77,-2.02),(-.39,-2.02),(-.01,-1.62),(.37,-1.46),(.75,-1.82),(1.15,-2.02)}{#2}{#3}}
\newcommand{\hpcaflowfonts}{%
  \renewcommand{\normalsize}{\fontsize{10}{12}\selectfont}%
  \renewcommand{\small}{\fontsize{9}{11}\selectfont}%
  \renewcommand{\large}{\fontsize{12}{14}\selectfont}%
  \renewcommand{\Large}{\fontsize{14.4}{18}\selectfont}%
  \renewcommand{\LARGE}{\fontsize{17.28}{22}\selectfont}%
  \normalsize}
\counterwithin{figure}{section}
\counterwithin{table}{section}
\numberwithin{equation}{section}

\newtheorem{theorem}{Theorem}[section]
\newtheorem{corollary}[theorem]{Corollary}
\newtheorem{lemma}[theorem]{Lemma}
\newtheorem{proposition}[theorem]{Proposition}
\theoremstyle{remark}
\newtheorem{remark}[theorem]{Remark}

\DeclareMathAlphabet\mathbfcal{OMS}{cmsy}{b}{n}
\newcommand{\diag}{\textrm{diag}}
\newcommand{\tr}{\textrm{tr}}
\newcommand{\spa}{\textrm{sp}}
\newcommand{\sign}{\textrm{sign}}

\newcommand{\bmf}[1]{\bm{\mathfrak{#1}}}
\newcommand{\mf}[1]{\mathfrak{#1}}
\newcommand{\bmc}[1]{\bm{\mathcal{#1}}}
\newcommand{\Hy}{\mathfrak{H}}
\newcommand{\HH}{\mathbb{H}}
\newcommand{\FF}{\mathbb{F}}

\graphicspath{{figures/}{./}}

\begin{document}

\title{\bf Smooth and Sparse Principal Components for Hybrid Functional and Vector Data}
\author{Soroush Mahmoudiandehkordi$^1$, Yue Zhao$^2$,
and Mehdi Maadooliat$^1$\thanks{Corresponding Author: mehdi.maadooliat@mu.edu}
\vspace{.1in}\\
  $^1$Department of Mathematical and Statistical Sciences,\\ Marquette University, USA
\vspace{.1in}\\
  $^2$Division of Biostatistics and Health Data Science,\\ University of Minnesota, USA
}
\date{}
\maketitle

\begin{abstract}
Biomedical studies increasingly measure two kinds of variables on the same units: curves, such as gene expression over the cell cycle, and vectors of scalar features, such as transcription factor binding scores. We study principal component analysis for such hybrid functional and vector data, with the aim of producing components that are easy to read: smooth curve patterns, a short list of scalar features, and scores that are nonzero only for the units that carry a pattern. Each observation is placed in the product of a Euclidean space and a multivariate functional Hilbert space, and the sample is represented by a data operator whose singular value decomposition reproduces the eigen-elements of the sample hybrid covariance operator. Because scores and loadings enter this decomposition as separate factors, a roughness penalty on the functional loadings can be combined with sparsity penalties on the functional loadings, the vector loadings and the scores. We give an alternating thresholding algorithm, closed-form cross-validation and generalized cross-validation criteria for the smoothing parameters, cross-validation for the sparsity levels, and a projection-based measure of explained variance for non-orthogonal components. %
In a simulation study with 8{,}100 data sets in which the scores are sparse and the functional loadings vanish on parts of the domain, regularization reduced the median error of the functional loadings to between 6\% and 45\% of that of unregularized hybrid PCA, kept every relevant scalar variable and set most irrelevant ones to zero. In yeast cell-cycle data, which pair expression curves with binding scores for 106 transcription factors, the leading components order the genes by cell-cycle phase without using phase labels, and the transcription factors with the largest loadings are known regulators of the corresponding phases.%
\end{abstract}

\noindent%

\setstretch{1.45}

\section{Introduction}
\label{sec:intro}

Advances in data collection now routinely produce studies in which each experimental unit is described by more than one type of measurement. A common and important case pairs \emph{functional} observations, such as a gene expression trajectory over the cell cycle or a renogram curve, with a \emph{vector} of scalar measurements, such as transcription factor (TF) binding scores, pharmacokinetic summaries or clinical covariates. We refer to such observations as hybrid functional and vector data, or simply hybrid data. Principal component analysis (PCA) of each modality on its own is well established: functional principal component analysis (FPCA) summarizes the dominant modes of variation of curves \citep{ramsay2005,shang2014survey}, and classical PCA does the same for vectors \citep{jolliffe2002}. Analysing the two modalities separately, however, ignores the directions of joint variation between them and typically produces two sets of scores that remain correlated with one another \citep{jang2021principal}. Section~\ref{sec:example} describes the data set that motivates this paper, in which expression curves of yeast genes are paired with binding scores for 106 TFs; a useful analysis must say which temporal patterns dominate, which TFs are involved in each, and which genes follow each pattern.

PCA for hybrid data was discussed by \citet[Ch.~10]{ramsay2005}, who suggest concatenating the vector part with basis coefficients of the functional part and applying classical PCA to the augmented vector.
\citet{jang2021principal} placed the problem on a firmer footing by introducing a Hilbert space whose elements are pairs of a (multivariate) function and a vector, defining the associated covariance operator, and basing hybrid functional and vector PCA (HFV-PCA) on its eigen-decomposition. HFV-PCA yields hybrid PCs with the same structure as each observation and a single set of uncorrelated scores, and it is estimated by combining the output of separate FPCA/MFPCA and classical PCA, which accommodates sparse and irregular functional designs.
The term ``hybrid principal components analysis'' has also been used by \citet{scheffler2020hybrid} for region-referenced longitudinal functional EEG data; there the hybrid structure refers to combining vector and functional decompositions along different dimensions of a single high-dimensional functional process, which is a different problem from the one considered here. Matrix-factorization approaches to multi-source data, such as JIVE \citep{lock2013jive}, separate joint and individual structure across several multivariate blocks but do not exploit the functional nature of a block, while supervised approaches \citep{li2016supsvd,li2016supervised} let one data type guide the decomposition of another rather than treating both symmetrically.

What HFV-PCA does not provide is regularization. Its components come from an eigen-decomposition, so the functional part of a component can be rough, every scalar variable receives a nonzero weight, and every unit receives a nonzero score. For a single data type, each of these problems has a known remedy. Roughness penalties smooth functional principal components (PCs) \citep{rice1991estimating,silverman1996smoothed,huang2008functional}, sparsity penalties localize them \citep{lei,interpretableFPCA,spfca}, and penalized low-rank approximations give sparse loadings in multivariate PCA \citep{spca_zou,spca_shen,witten2009penalized}; \citet{allen} and \citet{zhao2026sparse} combine smoothness and sparsity in one regularized singular value decomposition (SVD). Multivariate FPCA (MFPCA) \citep{chiou2014multivariate,happ2018multivariate} has regularized versions as well \citep{kayano2009functional,ReMFPCA}, and \citet{zhao2025fsvd} showed that computing MFPCA from the SVD of the sample data operator makes it possible to penalize the PC scores in addition to the functional PCs. None of these methods includes a vector block, and to our knowledge no regularized version of hybrid PCA has been proposed.

We fill this gap by carrying the data-operator formulation of \citet{zhao2025fsvd} over to the hybrid space of \citet{jang2021principal}. The unpenalized theory transfers with little change: the SVD of the hybrid data operator recovers the eigen-elements of the sample hybrid covariance operator, so that without penalties our components, which we call hybrid PCA (HPCA) components, target the same quantities as HFV-PCA, and the truncated SVD is the best low-rank approximation of the data. We therefore state these results compactly and refer to \citet{zhao2025fsvd} for arguments that do not depend on the hybrid structure. The hybrid structure matters for regularization. With the scores, the vector loading and the functional loading as separate factors, a component can be smooth and locally supported in its functional part, sparse in its vector part and sparse in its scores, so that it points to a stretch of the curve, a short list of scalar variables and a subset of units. The smoothing acts on the functional block only, and a weight in the inner product sets the balance between the two data types. We develop the penalized criterion, an alternating thresholding algorithm, closed-form cross-validation (CV) and generalized cross-validation (GCV) criteria for the smoothing parameters, CV for the three sparsity levels, and a measure of explained variance for non-orthogonal components.

Section~\ref{sec:example} introduces the yeast data. Section~\ref{sec:hfsvd} sets up the hybrid space and the hybrid SVD, Section~\ref{sec:rehpca} introduces the penalties, and Section~\ref{sec:algorithm} covers computation, tuning and explained variance. Section~\ref{sec:simulation} reports a simulation study, Section~\ref{sec:realdata} returns to the yeast data, and Section~\ref{sec:discussion} discusses limitations. Proofs and additional algorithms are in the Appendix.
\section[Motivating example: yeast cell-cycle data]{Motivating example: yeast cell-cycle data}
\label{sec:example}

\begin{figure}[!htbp]
\centering
\includegraphics[width=\textwidth]{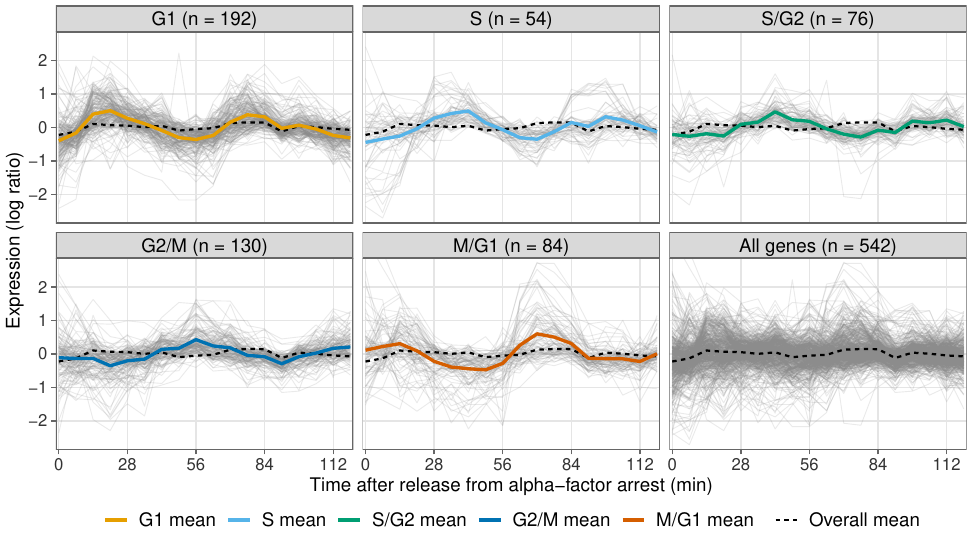}
\caption[Expression curves of the yeast genes by phase class]{Expression profiles (log ratios at 18 time points, 7 minutes apart) of the 542 yeast genes, by the phase class of \citet{spellman1998comprehensive}; $n$ is the number of genes. Grey: profiles of the genes of the panel; solid: mean of the class; dashed: mean of all 542 genes. The last panel shows all genes, including 6 without a phase label. Seven of the 9756 values lie outside the plotted range.}
\label{fig:raw}
\end{figure}

The cell cycle of the budding yeast \emph{Saccharomyces cerevisiae} has repeatedly been used to study how gene expression relates to transcriptional regulation. For the functional part we use the expression profiles of the $\alpha$-factor synchronization experiment of \citet{spellman1998comprehensive}, recorded at 18 time points 7 minutes apart, which span about two cell cycles. For the vector part we use binding scores of 106 transcription factors (TFs), measured on the same genes in the ChIP--chip experiments of \citet{lee2002transcriptional}. After genes with missing values in either source are removed, following the preprocessing of \citet{chun2010sparse}, \citet{chen2012sparse} and \citet{li2016supervised}, $n=542$ genes remain. Their expression curves are shown in Figure~\ref{fig:raw}.
The figure groups the genes by the five phase classes of \citet{spellman1998comprehensive} (G1, S, S/G2, G2/M and M/G1, with 192, 54, 76, 130 and 84 genes; 6 genes have no class). Each class peaks at its own time in the first cycle and again about one cycle later, while the mean over all genes is nearly flat. The classes are not used in the analyses of Section~\ref{sec:realdata}; they serve only to interpret the components.
All 536 of these genes that could be matched to systematic gene names belong to the set of cell-cycle-regulated genes identified by \citet{spellman1998comprehensive}.

Each gene is thus a hybrid observation: a curve over the time interval together with a vector in $\mathbb{R}^{106}$. Two questions are of interest: which temporal patterns dominate expression over the cell cycle, and which TFs are associated with these patterns. Earlier analyses addressed them one at a time. \citet{zhao2004functional} studied the temporal patterns by projecting the curves onto a Fourier basis and applying PCA to the coefficients. \citet{chun2010sparse} and \citet{chen2012sparse} regressed expression on TF binding, using sparse partial least squares and sparse reduced-rank regression, respectively, and SupSFPCA \citep{li2016supervised} uses the binding data to supervise the decomposition of the curves. In each case one data type acts as the response or as auxiliary information for the other.

An unsupervised analysis that treats the curves and the binding scores symmetrically could address both questions at once, provided its output is easy to read. Three requirements follow. The functional part of a component should be smooth, so that it can be read as a temporal pattern. Its vector part should involve a limited number of TFs, so that it can be compared with lists of known cell-cycle regulators, such as the 21 TFs compiled by \citet{wang2007group}. And its scores should be nonzero only for genes that follow the pattern. Unregularized hybrid PCA enforces none of these requirements. The method of Sections~\ref{sec:hfsvd}--\ref{sec:algorithm} is designed to meet all three, and Section~\ref{sec:realdata} applies it to these data.
\section[Hybrid PCA as an SVD of the data operator]{Hybrid PCA as an SVD of the data operator}
\label{sec:hfsvd}

We first fix notation for the functional part. For $j=1,\ldots,p$, let $\mathcal{T}_j\subset\mathbb{R}$ be compact and $H_j=L^2(\mathcal{T}_j)$, with $\langle\eta,\zeta\rangle_{H_j}=\int_{\mathcal{T}_j}\eta(t)\zeta(t)\,dt$. A $p$-variate function is an element of $\HH=H_1\times\cdots\times H_p$, with $\langle\bm{\eta},\bm{\zeta}\rangle_{\HH}=\sum_{j=1}^p\langle\eta_j,\zeta_j\rangle_{H_j}$; this is the space used for multivariate FPCA by \citet{ReMFPCA} and \citet{zhao2025fsvd}. For the operator theory used below, see \citet{hsing2015theoretical}.

\subsection[The hybrid space]{The hybrid space}
\label{sec:hybridspace}
A hybrid observation pairs a vector of $m$ scalar measurements with a $p$-variate function. Following \citet{jang2021principal}, we work in $\Hy:=\mathbb{R}^m\times\HH$ with a weighted inner product, defined for $\mf{h}_k=(\bm{h}_k,\bm{\eta}_k)\in\Hy$, $k=1,2$, and a weight $\omega>0$ by
\begin{equation}\label{eq:hybrid-inner}
    \langle \mf{h}_1,\mf{h}_2\rangle_{\Hy}
    := \bm{h}_1^\top\bm{h}_2 + \omega\,\langle\bm{\eta}_1,\bm{\eta}_2\rangle_{\HH}
     = \bm{h}_1^\top\bm{h}_2 + \omega\sum_{j=1}^{p}\int_{\mathcal{T}_j}\eta_{1,j}(t)\,\eta_{2,j}(t)\,dt,
\end{equation}
and norm $\Vert\cdot\Vert_{\Hy}=\langle\cdot,\cdot\rangle_{\Hy}^{1/2}$, which makes $\Hy$ a separable Hilbert space. The two parts are usually measured on unrelated scales, and $\omega$ sets how much each contributes to a component; Section~\ref{sec:omega} discusses its role and choice.
For elements $a$ and $b$ of Hilbert spaces $\mathbb{A}$ and $\mathbb{B}$, $a\otimes b:\mathbb{A}\to\mathbb{B}$ denotes the rank-one operator $h\mapsto\langle a,h\rangle_{\mathbb{A}}\,b$. If $\mf{Z}=(\bm{X},\bmc{Y})$ is a random element of $\Hy$ with $\mathsf{E}\Vert\mf{Z}\Vert_{\Hy}^2<\infty$ and mean $\bm{\mu}_{\mf{Z}}=(\bm{\mu}_{\bm{X}},\bm{\mu}_{\bmc{Y}})$, its covariance operator $\bmc{C}_{\mf{Z}}=\mathsf{E}\{(\mf{Z}-\bm{\mu}_{\mf{Z}})\otimes(\mf{Z}-\bm{\mu}_{\mf{Z}})\}$ contains, as blocks, the covariance matrix of $\bm{X}$, the covariance operator of $\bmc{Y}$ and the cross-covariance between the two parts \citep[Sec.~2.3]{jang2021principal}.

A sample of $n$ hybrid observations will be handled as a linear map from $\mathbb{R}^n$ into $\Hy$. Let $\FF^{n\times(m+p)}$ be the space of operators $\bmf{A}:\mathbb{R}^n\to\Hy$ of the form $\bmf{A}\bm{b}=\sum_{i=1}^n b_i\,\mf{a}_i$, with $\mf{a}_i\in\Hy$ and $\bm{b}=(b_1,\ldots,b_n)^\top$, written $\bmf{A}=[\mf{a}_i]_{i=1}^n$. For two such operators $\bmf{A}_1=[\mf{a}_i^{(1)}]_{i=1}^n$ and $\bmf{A}_2=[\mf{a}_i^{(2)}]_{i=1}^n$ we use the Frobenius-type inner product and norm
\[
\langle\bmf{A}_1,\bmf{A}_2\rangle_{\FF}:=\sum_{i=1}^n\langle\mf{a}_i^{(1)},\mf{a}_i^{(2)}\rangle_{\Hy},
\qquad
\Vert\bmf{A}\Vert_{\FF}=\langle\bmf{A},\bmf{A}\rangle_{\FF}^{1/2}.
\]

\subsection[The hybrid data operator and its SVD]{The hybrid data operator and its SVD}
\label{sec:dataoperator}
Let $\mf{z}_i=(\bm{x}_i,\bm{y}_i)\in\Hy$, $i=1,\ldots,n$, be centered hybrid observations, where $\bm{x}_i=(x_{i1},\ldots,x_{im})^\top\in\mathbb{R}^m$ is the vector part and $\bm{y}_i=(y_{i1},\ldots,y_{ip})\in\HH$ is the functional part. The \emph{hybrid data operator} is $\bmf{Z}:=[\mf{z}_i]_{i=1}^n\in\FF^{n\times(m+p)}$. Its vector block is the $n\times m$ matrix $\bm{X}=[\bm{x}_1,\ldots,\bm{x}_n]^\top$ and its functional block is the functional data operator $\mathbfcal{Y}=[\bm{y}_i]_{i=1}^n$ of \citet{zhao2025fsvd}.

\begin{proposition}\label{prop:adjoint}
The operator $\bmf{Z}$ is linear, bounded and of finite rank $L:=\dim\spa\{\mf{z}_i\}_{i=1}^n\le n$. Its adjoint $\bmf{Z}^*:\Hy\to\mathbb{R}^n$ is $\bmf{Z}^*\mf{a}=(\langle\mf{z}_1,\mf{a}\rangle_{\Hy},\ldots,\langle\mf{z}_n,\mf{a}\rangle_{\Hy})^\top$, and $\bmf{Z}\circ\bmf{Z}^*=(n-1)\,\widehat{\bmc{C}}_{\mf{Z}}$, where $\widehat{\bmc{C}}_{\mf{Z}}=(n-1)^{-1}\sum_{i=1}^n\mf{z}_i\otimes\mf{z}_i$ is the sample hybrid covariance operator.
\end{proposition}

\begin{theorem}[Hybrid SVD]\label{thm:hsvd}
There are orthonormal elements $\mf{v}_1,\ldots,\mf{v}_L$ of $\Hy$, orthonormal vectors $\bm{u}_1,\ldots,\bm{u}_L$ in $\mathbb{R}^n$ and numbers $\lambda_1\ge\cdots\ge\lambda_L>0$ such that
\begin{equation}\label{eq:hsvd}
\bmf{Z}=\sum_{\ell=1}^L\sqrt{\lambda_\ell}\;\bm{u}_\ell\otimes\mf{v}_\ell,
\qquad
\bmf{Z}^*=\sum_{\ell=1}^L\sqrt{\lambda_\ell}\;\mf{v}_\ell\otimes\bm{u}_\ell .
\end{equation}
Moreover:
\begin{enumerate}[(a)]
\item $\bm{u}_\ell=\bmf{Z}^*\mf{v}_\ell/\sqrt{\lambda_\ell}$, and $\{\mf{v}_\ell\}_{\ell=1}^L$ is an orthonormal basis of the range of $\bmf{Z}$;
\item $\mf{v}_\ell$ is an eigen-element of $\widehat{\bmc{C}}_{\mf{Z}}$ with eigenvalue $\lambda_\ell/(n-1)$, and it maximizes $\langle\widehat{\bmc{C}}_{\mf{Z}}\mf{h},\mf{h}\rangle_{\Hy}$ over $\mf{h}$ with $\Vert\mf{h}\Vert_{\Hy}=1$ and $\langle\mf{h},\mf{v}_k\rangle_{\Hy}=0$ for $k<\ell$;
\item $\Vert\bmf{Z}\Vert_{\FF}^2=\sum_{\ell=1}^L\lambda_\ell$, and for $1\le r\le L$ the truncation $\sum_{\ell\le r}\sqrt{\lambda_\ell}\,\bm{u}_\ell\otimes\mf{v}_\ell$ minimizes $\Vert\bmf{Z}-\sum_{\ell\le r}\bm{w}_\ell\otimes\mf{h}_\ell\Vert_{\FF}^2$ over $\bm{w}_\ell\in\mathbb{R}^n$ and orthonormal $\mf{h}_\ell\in\Hy$, with minimum value $\sum_{\ell>r}\lambda_\ell$.
\end{enumerate}
\end{theorem}

Proposition~\ref{prop:adjoint} and Theorem~\ref{thm:hsvd} are the hybrid counterparts of Propositions~1--3, Theorems~1--3 and Corollary~1 of \citet{zhao2025fsvd}. Their proofs use only the Hilbert-space structure of $\HH$ and the finite rank of the data operator, so they carry over with $\HH$ replaced by $\Hy$; Appendix~\ref{app:proofs} gives the step in which the weight $\omega$ enters.

We call $\mf{v}_\ell=(\bm{v}_\ell,\bm{\psi}_\ell)$ the $\ell$th hybrid PC, with vector loading $\bm{v}_\ell\in\mathbb{R}^m$ and functional loading $\bm{\psi}_\ell\in\HH$, and $\bm{u}_\ell$ its normalized scores; by part~(a), unit $i$ has score $u_{i\ell}=\langle\mf{z}_i,\mf{v}_\ell\rangle_{\Hy}/\sqrt{\lambda_\ell}$.

Parts~(a)--(c) with $r=1$ give the variational form on which the regularized method is built. The leading hybrid PC solves
\begin{equation}\label{eq:rank1}
\min_{\Vert\mf{v}\Vert_{\Hy}=1,\ \bm{u}\in\mathbb{R}^n}\ \Vert\bmf{Z}-\bm{u}\otimes\mf{v}\Vert_{\FF}^2,
\end{equation}
with solution $\mf{v}=\mf{v}_1$ and $\bm{u}=\bmf{Z}^*\mf{v}_1=\sqrt{\lambda_1}\,\bm{u}_1$, and the same $\mf{v}_1$ maximizes the variance $\langle\widehat{\bmc{C}}_{\mf{Z}}\mf{h},\mf{h}\rangle_{\Hy}$ over unit-norm $\mf{h}$.

\begin{remark}[Relation to existing hybrid PCA]\label{rem:relation}
By Theorem~\ref{thm:hsvd}, the unpenalized HPCA components are the eigen-elements of the sample hybrid covariance operator, which is the sample counterpart of the operator whose eigen-decomposition defines HFV-PCA \citep{jang2021principal}. The two approaches therefore target the same population components; they differ in how the components are computed (directly from the data operator here, by combining separate FPCA and PCA in HFV-PCA) and, crucially for this paper, in that the data-operator formulation admits penalties on the scores and loadings. When the functional part is represented in an orthonormal basis, the unpenalized problem also coincides with the augmented-vector approach of \citet[Ch.~10]{ramsay2005}.
\end{remark}
\section[Smooth and sparse hybrid principal components]{Smooth and sparse hybrid principal components}
\label{sec:rehpca}

In~\eqref{eq:rank1} the scores and the hybrid loading are separate arguments, and the loading itself has a vector part and a functional part. A penalty can therefore be attached to each of $\bm{u}$, $\bm{v}$ and $\bm{\psi}$, whereas in the eigen-problem for $\widehat{\bmc{C}}_{\mf{Z}}$, on which HFV-PCA is based, only the loading appears. We first describe what each penalty is for (Section~\ref{sec:roles}), then state the criterion (Section~\ref{sec:criterion}), discuss the weight $\omega$ (Section~\ref{sec:omega}), give the score update (Section~\ref{sec:threshold}) and show how the criterion simplifies when only smoothness is penalized (Section~\ref{sec:halfsmooth}).

\subsection[What the penalties are for]{What the penalties are for}
\label{sec:roles}
A fitted component can be read as a statement of the form: \emph{these units} vary together along \emph{this temporal pattern} and \emph{these scalar variables}. Each element of the statement corresponds to one factor of the rank-one term $\bm{u}\otimes\mf{v}$, and each can be made easier to read by its own penalty. A roughness penalty on $\bm{\psi}$ removes high-frequency wiggles, so that the functional loading can be read as a pattern \citep{rice1991estimating,silverman1996smoothed,huang2008functional}. Sparsity in the basis coefficients of $\bm{\psi}$ sets the loading to zero on part of the domain when a local basis such as B-splines is used, which localizes the pattern \citep{lei,spfca}. Sparsity in $\bm{v}$ selects the scalar variables that take part in the component, as in sparse PCA \citep{spca_zou,spca_shen}; in the yeast data these are TFs. Sparsity in $\bm{u}$ sets to zero the scores of units that do not follow the pattern, an idea introduced for functional data by \citet{zhao2025fsvd}; in the yeast data these units are genes. Of the four penalties, the one on $\bm{v}$ has no counterpart in purely functional methods.

\subsection[The penalized criterion]{The penalized criterion}
\label{sec:criterion}
Smoothness is measured in the Sobolev space $W_j^2$ of functions $\eta$ on $\mathcal{T}_j$ for which $\eta$ and $\eta'$ are absolutely continuous and $\eta''\in H_j$. For smoothing parameters $\bm{\alpha}=(\alpha_1,\ldots,\alpha_p)^\top$ with $\alpha_j\ge0$, let $\Vert\bm{\psi}\Vert_{\bm{\alpha}}^2=\sum_{j=1}^p(\Vert\psi_j\Vert_{H_j}^2+\alpha_j\Vert\mathcal{D}^2\psi_j\Vert_{H_j}^2)$, where $\mathcal{D}^2$ is the second derivative, and extend it to hybrid loadings by $\Vert\mf{v}\Vert_{\bm{\alpha}}^2:=\Vert\bm{v}\Vert^2+\Vert\bm{\psi}\Vert_{\bm{\alpha}}^2$. A regularized hybrid PC solves
\begin{equation}\label{eq:penalized}
\min_{\bm{u},\,\mf{v}=(\bm{v},\bm{\psi}):\ \Vert\mf{v}\Vert_{\bm{\alpha}}=1}\
\Vert\bmf{Z}-\bm{u}\otimes\mf{v}\Vert_{\FF}^2+\mathcal{P}_{\bm{\theta}}(\bm{u},\mf{v}),
\end{equation}
with penalty
\begin{equation}\label{eq:penalty}
\mathcal{P}_{\bm{\theta}}(\bm{u},\mf{v})
=\bm{u}^\top\bm{u}\sum_{j=1}^p\alpha_j\Vert\mathcal{D}^2\psi_j\Vert_{H_j}^2
+\sum_{i=1}^n p_{\gamma_1}(|u_i|)
+\mathcal{P}_{\gamma_2}(\bm{\psi})
+\sum_{k=1}^m p_{\gamma_3}(|v_k|),
\end{equation}
where $\bm{\theta}=(\bm{\alpha},\gamma_1,\gamma_2,\gamma_3)$ collects the tuning parameters. The first term penalizes the curvature of the functional loading, scaled by $\bm{u}^\top\bm{u}$ as in \citet{huang2008functional}. The penalties $p_{\gamma_1}$, $\mathcal{P}_{\gamma_2}$ and $p_{\gamma_3}$, with $\gamma_1,\gamma_2,\gamma_3\ge0$, induce sparsity in the scores, the functional loading and the vector loading; in the basis representation of Section~\ref{sec:algorithm}, $\mathcal{P}_{\gamma_2}$ acts on the basis coefficients of $\bm{\psi}$.
When all tuning parameters are zero,~\eqref{eq:penalized} reduces to~\eqref{eq:rank1}.

\subsection[The weight between the two parts]{The weight between the two parts}
\label{sec:omega}
The weight $\omega$ in~\eqref{eq:hybrid-inner} decides how much the functional part counts relative to the vector part. Replacing each $\bm{y}_i$ by $\omega^{1/2}\bm{y}_i$ turns $\langle\cdot,\cdot\rangle_{\Hy}$ into the unweighted inner product, so in the rest of this section and in Section~\ref{sec:algorithm} we take $\omega=1$, with the understanding that the functional part has been rescaled. The value of $\omega$ still matters. When it is small, the components are driven by the variation of the scalar variables and the functional loadings play a minor role; when it is large, the components approach those of an MFPCA of the curves alone. A natural default, analogous to standardizing variables before PCA, equates the total variation of the two parts; this is the choice used in Section~\ref{sec:realdata}, and it corresponds to the normalization of \citet{jang2021principal}, which places the reciprocal weight on the vector part. Because the penalties act on the rescaled data, the tuning parameters selected in Section~\ref{sec:tuning} are conditional on $\omega$, which should therefore be fixed before tuning.

\subsection[Score updates by thresholding]{Score updates by thresholding}
\label{sec:threshold}
With the loading held fixed, criterion~\eqref{eq:penalized} separates over units, and each score is obtained by thresholding.

\begin{lemma}\label{lem:threshold}
Fix $\mf{v}$ with $\Vert\mf{v}\Vert_{\bm{\alpha}}=1$ and let $w_i=\langle\mf{z}_i,\mf{v}\rangle_{\Hy}$. The scores minimizing~\eqref{eq:penalized} are $\hat{u}_i=h_{\gamma_1}(w_i)$, $i=1,\ldots,n$, where $h_{\gamma}$ is the thresholding rule associated with $p_{\gamma}$; for the soft-thresholding penalty $p_\gamma(|u|)=2\gamma|u|$, for instance, $h_\gamma(w)=\sign(w)(|w|-\gamma)_+$.
\end{lemma}
The hard-thresholding penalty and the SCAD penalty of \citet{fan2001variable} can be used in the same way; their thresholding rules are given in Lemma~2 of \citet{spca_shen} and Lemma~1 of \citet{zhao2025fsvd}. In Algorithm~\ref{alg:power} the same rules are applied coordinatewise to $\bm{v}$ and to the basis coefficients of $\bm{\psi}$.

\subsection[Smoothness only: a half-smoothed SVD]{Smoothness only: a half-smoothed SVD}
\label{sec:halfsmooth}
The smoothness penalty can be absorbed into the data by a change of variables. With $\mathcal{Q}=\mathcal{R}^*\mathcal{R}$ and $\mathcal{R}=\mathcal{D}^2$, let $\mathcal{S}_{\alpha_j}=(\mathcal{I}+\alpha_j\mathcal{Q})^{-1/2}$ be the half-smoothing operator on $H_j$ \citep{silverman1996smoothed,ReMFPCA} and $\mathbfcal{S}_{\bm{\alpha}}=\diag(\mathcal{S}_{\alpha_1},\ldots,\mathcal{S}_{\alpha_p})$. On the hybrid space we use
\[
\bmf{S}_{\bm{\alpha}}:=\bm{I}_m\oplus\mathbfcal{S}_{\bm{\alpha}}:\ \Hy\to\Hy,\qquad
\bmf{S}_{\bm{\alpha}}(\bm{h},\bm{\eta})=(\bm{h},\mathbfcal{S}_{\bm{\alpha}}\bm{\eta}),
\]
which smooths the functional part, leaves the vector part alone and satisfies $\Vert\bmf{S}_{\bm{\alpha}}^{-1}\mf{v}\Vert_{\Hy}=\Vert\mf{v}\Vert_{\bm{\alpha}}$.

\begin{corollary}\label{cor:halfsmooth}
Let $\tilde{\mf{v}}=\bmf{S}_{\bm{\alpha}}^{-1}\mf{v}=(\bm{v},\mathbfcal{S}_{\bm{\alpha}}^{-1}\bm{\psi})$ and $\tilde{\bmf{Z}}=\bmf{S}_{\bm{\alpha}}\bmf{Z}=[(\bm{x}_i,\mathbfcal{S}_{\bm{\alpha}}\bm{y}_i)]_{i=1}^n$. When $\gamma_1=\gamma_2=\gamma_3=0$, the criterion in~\eqref{eq:penalized} equals
\[
\Vert\bmf{Z}\Vert_{\FF}^2-\Vert\tilde{\bmf{Z}}\Vert_{\FF}^2+\Vert\tilde{\bmf{Z}}-\bm{u}\otimes\tilde{\mf{v}}\Vert_{\FF}^2 .
\]
\end{corollary}
Thus, if only smoothness is penalized, the regularized components are obtained by smoothing the functional part of every observation with $\mathbfcal{S}_{\bm{\alpha}}$, computing the ordinary hybrid SVD of the result and mapping the functional loadings back through $\bm{\psi}=\mathbfcal{S}_{\bm{\alpha}}\tilde{\bm{\psi}}$. The vector part passes through unchanged, so smoothing in HPCA is a block operation. The score vectors are then singular vectors of $\tilde{\bmf{Z}}$ and, if the components are extracted jointly, mutually orthogonal (Section~\ref{sec:variability}).
\section[Computation]{Computation}
\label{sec:algorithm}

\subsection[Basis representation]{Basis representation}
\label{sec:matrix}
In practice each curve is stored through its coefficients in a finite basis, and the criterion becomes a matrix problem. Let $\{\nu_j^k\}_{k=1}^{d_j}$ span a subspace of $H_j$ and write $y_{ij}(t)=\bm{\nu}_j(t)^\top\bm{c}_{ij}$ and $\psi_j(t)=\bm{\nu}_j(t)^\top\bm{b}_j$, with $\bm{c}_{ij},\bm{b}_j\in\mathbb{R}^{d_j}$, $\bm{\nu}_j=(\nu_j^1,\ldots,\nu_j^{d_j})^\top$ and $d=\sum_{j=1}^p d_j$. Let $\bm{c}_i=(\bm{c}_{i1}^\top,\ldots,\bm{c}_{ip}^\top)^\top$, $\bm{C}=[\bm{c}_1,\ldots,\bm{c}_n]^\top\in\mathbb{R}^{n\times d}$, $\bm{b}=(\bm{b}_1^\top,\ldots,\bm{b}_p^\top)^\top$, let $\bm{G}=\diag(\bm{G}_1,\ldots,\bm{G}_p)$ with Gram matrices $\bm{G}_j=[\langle\nu_j^k,\nu_j^{k'}\rangle_{H_j}]_{k,k'=1}^{d_j}$, and let $\bm{D}_{\bm{\alpha}}=\diag(\alpha_1\bm{D}_1,\ldots,\alpha_p\bm{D}_p)$ with $\bm{D}_j=[\langle\mathcal{D}^2\nu_j^k,\mathcal{D}^2\nu_j^{k'}\rangle_{H_j}]_{k,k'}$. Then $\langle\bm{y}_i,\bm{\psi}\rangle_{\HH}=\bm{c}_i^\top\bm{G}\bm{b}$ and $\sum_j\alpha_j\Vert\mathcal{D}^2\psi_j\Vert^2_{H_j}=\bm{b}^\top\bm{D}_{\bm{\alpha}}\bm{b}$, and, apart from the sparsity terms, the criterion in~\eqref{eq:penalized} becomes
\begin{equation}\label{eq:trace}
\tr(\bm{C}\bm{G}\bm{C}^\top)-2\bm{u}^\top\bm{C}\bm{G}\bm{b}+\bm{u}^\top\bm{u}\,\bm{b}^\top(\bm{G}+\bm{D}_{\bm{\alpha}})\bm{b}
+\tr(\bm{X}\bm{X}^\top)-2\bm{u}^\top\bm{X}\bm{v}+\bm{u}^\top\bm{u}\,\bm{v}^\top\bm{v}.
\end{equation}
With $\tilde{\bm{C}}=\bm{C}\bm{G}^{1/2}$, $\tilde{\bm{b}}=\bm{G}^{1/2}\bm{b}$ and $\bm{\Omega}_{\bm{\alpha}}=\bm{G}^{-1/2}\bm{D}_{\bm{\alpha}}\bm{G}^{-1/2}$, minimizing~\eqref{eq:trace} is equivalent to minimizing
\begin{equation}\label{eq:matrixform}
\Vert\bm{Z}-\bm{u}\tilde{\bm{v}}^\top\Vert_F^2+\bm{u}^\top\bm{u}\;\tilde{\bm{b}}^\top\bm{\Omega}_{\bm{\alpha}}\tilde{\bm{b}},
\qquad
\bm{Z}=[\bm{X}\ \ \tilde{\bm{C}}],\quad \tilde{\bm{v}}=(\bm{v}^\top,\tilde{\bm{b}}^\top)^\top .
\end{equation}
Thus the hybrid problem reduces to a penalized rank-one approximation of the $n\times(m+d)$ matrix $\bm{Z}$ in which only the columns corresponding to the functional part are smoothed. Let $\bm{S}_{\bm{\alpha}}=(\bm{G}+\bm{D}_{\bm{\alpha}})^{-1/2}$ and $\tilde{\bm{S}}_{\bm{\alpha}}=\bm{G}^{1/2}\bm{S}_{\bm{\alpha}}^2\bm{G}^{1/2}$; the latter is block diagonal and smooths the columns of $\tilde{\bm{C}}$, leaving $\bm{X}$ untouched.

\subsection[Alternating thresholding algorithm]{Alternating thresholding algorithm}
\label{sec:power}
For fixed scores, minimizing~\eqref{eq:matrixform} plus the sparsity penalties over the two parts of the loading decouples, up to the final normalization: the functional coefficients are obtained by smoothing and thresholding $\tilde{\bm{C}}^\top\bm{u}$, and the vector loading by thresholding $\bm{X}^\top\bm{u}$. For a fixed loading, the scores follow from Lemma~\ref{lem:threshold}. Alternating the three updates gives a block-coordinate scheme. We fit one component at a time and remove it from the data before fitting the next, so that each component has its own tuning parameters, a choice also made by \citet{huang2008functional} and \citet{zhao2025fsvd}.
The procedure is summarized in Algorithm~\ref{alg:power} and illustrated in Figure~\ref{fig:hpca-flow}. The figure follows one hybrid PC through the algorithm: the vector part and the transformed basis coefficients of the functional part are combined into $\bm{Z}$; the score update, controlled by $\gamma_1$, and the loading update, controlled by $(\bm{\alpha},\gamma_2,\gamma_3)$, alternate until convergence; and the deflated data are passed back to extract the next component. Without any penalty, one sweep of the algorithm is one step of the power iteration for the leading singular pair of $\bm{Z}$.

\begin{figure}[t]
\centering
\begin{algorithm}[H]
\caption{Sequential penalized hybrid power algorithm for regularized HPCA.\label{alg:power}}
\begin{algorithmic}[1]
\State Initialize $\tilde{\bm{b}}\in\mathbb{R}^{d}$ and $\bm{v}\in\mathbb{R}^{m}$.
\State Repeat until convergence:
\begin{enumerate}[(a)]
  \item $\bm{u}\leftarrow h_{\gamma_1}(\tilde{\bm{C}}\tilde{\bm{b}}+\bm{X}\bm{v})$, followed by normalization;
  \item $\tilde{\bm{b}}\leftarrow\bm{G}^{1/2}\,h_{\gamma_2}\bigl(\bm{G}^{-1/2}\tilde{\bm{S}}_{\bm{\alpha}}\tilde{\bm{C}}^\top\bm{u}\bigr)$;
  \item $\bm{v}\leftarrow h_{\gamma_3}(\bm{X}^\top\bm{u})$;
  \item normalize jointly: divide $\tilde{\bm{b}}$ and $\bm{v}$ by $\{\Vert\bm{v}\Vert^2+\tilde{\bm{b}}^\top(\bm{I}+\bm{\Omega}_{\bm{\alpha}})\tilde{\bm{b}}\}^{1/2}$, so that $\Vert\mf{v}\Vert_{\bm{\alpha}}=1$.
\end{enumerate}
\State Set $\bm{b}=\bm{G}^{-1/2}\tilde{\bm{b}}$, so that $\psi_j=\bm{\nu}_j^\top\bm{b}_j$.
\State Deflate $\tilde{\bm{C}}\leftarrow\tilde{\bm{C}}-\bm{u}\tilde{\bm{b}}^\top$ and $\bm{X}\leftarrow\bm{X}-\bm{u}\bm{v}^\top$, and proceed to the next hybrid PC.
\end{algorithmic}
\end{algorithm}
\end{figure}

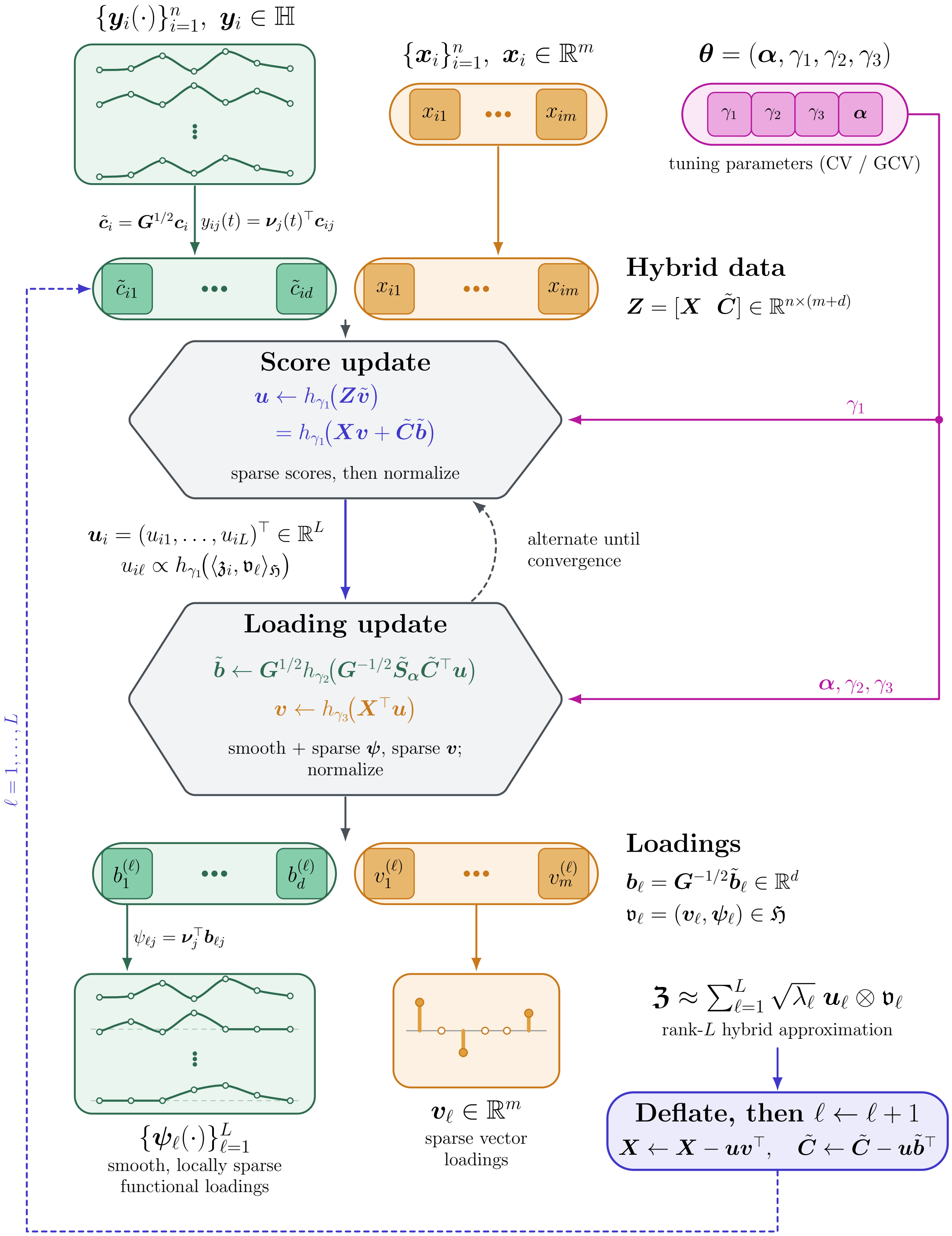
\begin{figure}[p]
\centering
{\hpcaflowfonts\adjustbox{margin=8pt,width=\textwidth,height=0.82\textheight,keepaspectratio}{%
\begin{tikzpicture}[x=1cm,y=1cm,line cap=round,line join=round]

\draw[rounded corners=4mm,draw=Func,fill=FuncFill,line width=1.2pt] (-7.5,-1.6) rectangle (-2.0,1.6);
\begin{scope}[shift={(-4.75,-0.1)},xscale=1.9,yscale=0.62] \inputcurves{Func}{FuncFill}{Func} \end{scope}
\node[mlab] at (-4.75,2.2) {$\{\bm y_i(\cdot)\}_{i=1}^{n},\ \bm y_i\in\HH$};

\node[pill,draw=Vec,fill=VecFill,minimum width=5.2cm,minimum height=1.4cm] (VI) at (2.2,0) {};
\node[vsq] at (0.75,0) {$x_{i1}$}; \hdotsat{2.2}{0}{Vec}; \node[vsq] at (3.65,0) {$x_{im}$};
\node[mlab] at (2.2,1.35) {$\{\bm x_i\}_{i=1}^{n},\ \bm x_i\in\mathbb R^m$};

\node[pill,draw=Tun,fill=TunFill,minimum width=5.4cm,minimum height=1.4cm] (TI) at (9.0,0) {};
\node[tsq] at (7.5,0) {$\gamma_1$}; \node[tsq] at (8.5,0) {$\gamma_2$};
\node[tsq] at (9.5,0) {$\gamma_3$}; \node[tsq] at (10.5,0) {$\bm\alpha$};
\node[mlab] at (9.0,1.35) {$\bm\theta=(\bm\alpha,\gamma_1,\gamma_2,\gamma_3)$};
\node[slab] at (9.0,-1.15) {tuning parameters (CV / GCV)};

\node[pill,draw=Func,fill=FuncFill,minimum width=5.8cm,minimum height=1.4cm] (ZF) at (-4.3,-4.0) {};
\node[pill,draw=Vec,fill=VecFill,minimum width=5.8cm,minimum height=1.4cm] (ZV) at (1.7,-4.0) {};
\node[fsq] at (-6.3,-4.0) {$\tilde c_{i1}$}; \hdotsat{-4.3}{-4.0}{Func}; \node[fsq] at (-2.3,-4.0) {$\tilde c_{id}$};
\node[vsq] at (-0.3,-4.0) {$x_{i1}$};    \hdotsat{1.7}{-4.0}{Vec};   \node[vsq] at (3.7,-4.0) {$x_{im}$};
\node[tlab,anchor=west] at (5.0,-3.55) {Hybrid data};
\node[lab,anchor=west] at (5.0,-4.4) {$\bm Z=[\bm X\ \ \tilde{\bm C}]\in\mathbb R^{n\times(m+d)}$};

\draw[flow,draw=Func] (-4.75,-1.65) -- node[left,slab]{$\tilde{\bm c}_i=\bm G^{1/2}\bm c_i$}
  node[right,slab]{$y_{ij}(t)=\bm\nu_j(t)^{\top}\bm c_{ij}$} (-4.75,-3.25);
\draw[flow,draw=Vec] (2.2,-0.75) -- (2.2,-3.25);

\draw[hex] (-6.3,-7.0) -- (-4.9,-5.2) -- (2.3,-5.2) -- (3.7,-7.0) -- (2.3,-8.8) -- (-4.9,-8.8) -- cycle;
\node[tlab] at (-1.3,-5.72) {Score update};
\node[lab,text=Lat] at (-1.3,-6.9)
  {$\begin{aligned}
     \bm u&\leftarrow h_{\gamma_1}\!\bigl(\bm Z\tilde{\bm v}\bigr)\\[1pt]
          &=h_{\gamma_1}\!\bigl(\bm X\bm v+\tilde{\bm C}\tilde{\bm b}\bigr)
   \end{aligned}$};
\node[slab] at (-1.3,-8.25) {sparse scores, then normalize};
\draw[flow,draw=Slate] (-1.3,-4.72) -- (-1.3,-5.15);

\draw[flow,draw=Lat,line width=1.5pt] (-1.3,-8.85) -- (-1.3,-11.15);
\node[lab,anchor=east] at (-1.65,-10.0)
  {$\begin{gathered}
     \bm u_i=(u_{i1},\ldots,u_{iL})^{\top}\in\mathbb R^{L}\\[-1pt]
     u_{i\ell}\propto h_{\gamma_1}\!\bigl(\langle\mf z_i,\mf v_\ell\rangle_{\Hy}\bigr)
   \end{gathered}$};

\draw[flow,draw=Slate,dashed] (1.6,-11.15) to[out=40,in=-40] (1.6,-8.85);
\node[slab,anchor=west,align=left] at (2.75,-10.0) {alternate until\\ convergence};

\draw[hex] (-6.3,-13.4) -- (-4.9,-11.2) -- (2.3,-11.2) -- (3.7,-13.4) -- (2.3,-15.6) -- (-4.9,-15.6) -- cycle;
\node[tlab] at (-1.3,-11.72) {Loading update};
\node[lab,text=Func] at (-1.3,-12.75)
  {$\tilde{\bm b}\leftarrow\bm G^{1/2}h_{\gamma_2}\!\bigl(\bm G^{-1/2}\tilde{\bm S}_{\bm\alpha}\tilde{\bm C}^{\top}\bm u\bigr)$};
\node[lab,text=Vec] at (-1.3,-13.65) {$\bm v\leftarrow h_{\gamma_3}\!\bigl(\bm X^{\top}\bm u\bigr)$};
\node[slab] at (-1.3,-14.75) {smooth + sparse $\bm\psi$, sparse $\bm v$;\\ normalize};

\node[pill,draw=Func,fill=FuncFill,minimum width=5.8cm,minimum height=1.4cm] (BF) at (-4.3,-17.4) {};
\node[pill,draw=Vec,fill=VecFill,minimum width=5.8cm,minimum height=1.4cm] (BV) at (1.7,-17.4) {};
\node[fsq] at (-6.3,-17.4) {$b^{(\ell)}_{1}$}; \hdotsat{-4.3}{-17.4}{Func}; \node[fsq] at (-2.3,-17.4) {$b^{(\ell)}_{d}$};
\node[vsq] at (-0.3,-17.4) {$v^{(\ell)}_{1}$}; \hdotsat{1.7}{-17.4}{Vec};  \node[vsq] at (3.7,-17.4) {$v^{(\ell)}_{m}$};
\node[tlab,anchor=west] at (5.0,-16.75) {Loadings};
\node[lab,anchor=west] at (5.0,-17.55) {$\bm b_\ell=\bm G^{-1/2}\tilde{\bm b}_\ell\in\mathbb R^{d}$};
\node[lab,anchor=west] at (5.0,-18.35) {$\mf v_\ell=(\bm v_\ell,\bm\psi_\ell)\in\Hy$};
\draw[flow,draw=Slate] (-1.3,-15.65) -- (-1.3,-16.68);

\draw[rounded corners=4mm,draw=Func,fill=FuncFill,line width=1.2pt] (-7.5,-22.9) rectangle (-2.0,-19.7);
\begin{scope}[shift={(-4.75,-21.35)},xscale=1.9,yscale=0.62] \loadingcurves{Func}{FuncFill}{Func} \end{scope}
\node[mlab] at (-4.75,-23.45) {$\{\bm\psi_\ell(\cdot)\}_{\ell=1}^{L}$};
\node[slab] at (-4.75,-24.35) {smooth, locally sparse\\ functional loadings};
\draw[flow,draw=Func] (-6.3,-18.12) -- node[right,slab]{$\psi_{\ell j}=\bm\nu_j^{\top}\bm b_{\ell j}$} (-6.3,-19.65);

\draw[rounded corners=4mm,draw=Vec,fill=VecFill,line width=1.2pt] (-0.2,-22.3) rectangle (3.6,-19.7);
\draw[Slate!60,line width=.7pt] (0.1,-21.0) -- (3.3,-21.0);
\foreach \xx/\len in {0.4/.65,0.9/0,1.4/-.5,1.9/0,2.4/0,2.9/.4}{
  \ifdim \len pt=0pt \filldraw[fill=white,draw=Vec,line width=.8pt] (\xx,-21.0) circle (2.2pt);
  \else \draw[VecL,line width=2.4pt] (\xx,-21.0) -- ++(0,\len);
        \filldraw[fill=VecL,draw=Vec,line width=.8pt] ($(\xx,-21.0)+(0,\len)$) circle (2.6pt); \fi}
\node[mlab] at (1.7,-22.85) {$\bm v_\ell\in\mathbb R^m$};
\node[slab] at (1.7,-23.75) {sparse vector\\ loadings};
\draw[flow,draw=Vec] (1.7,-18.12) -- (1.7,-19.65);

\node[mlab] at (8.6,-20.2) {$\bmf Z\approx\sum_{\ell=1}^{L}\sqrt{\lambda_\ell}\;\bm u_\ell\otimes\mf v_\ell$};
\node[slab] at (8.6,-21.0) {rank-$L$ hybrid approximation};

\draw[flow,draw=Tun] (TI.east) -- (12.3,0) -- (12.3,-7.0) -- (3.78,-7.0);
\draw[flow,draw=Tun] (12.3,-7.0) -- (12.3,-13.4) -- (3.78,-13.4);
\fill[Tun] (12.3,-7.0) circle (2.6pt);
\node[lab,text=Tun,anchor=south] at (10.4,-7.0) {$\gamma_1$};
\node[lab,text=Tun,anchor=south] at (10.4,-13.4) {$\bm\alpha,\gamma_2,\gamma_3$};

\node[draw=Lat,fill=LatFill,line width=1.4pt,rounded corners=6mm,align=center,inner sep=7pt] (DF) at (8.6,-23.3)
  {{\LARGE\bfseries Deflate, then $\ell\leftarrow\ell+1$}\\[4pt]
   {\Large $\bm X\leftarrow\bm X-\bm u\bm v^{\top},\quad
    \tilde{\bm C}\leftarrow\tilde{\bm C}-\bm u\tilde{\bm b}^{\top}$}};
\draw[flow,draw=Lat] (8.6,-21.4) -- (DF.north);
\draw[flow,draw=Lat,dashed] (DF.south) -- (8.6,-25.6) -- (-8.6,-25.6) -- (-8.6,-4.0)
  node[pos=0.5,sloped,above,slab,text=Lat]{$\ell=1,\ldots,L$} -- (ZF.west);

\end{tikzpicture}}}
\caption{Schematic of regularized HPCA computed by Algorithm~\ref{alg:power}. The basis coefficients of the functional part, $\tilde{\bm{c}}_i=\bm{G}^{1/2}\bm{c}_i$, and the vector part, $\bm{x}_i$, form $\bm{Z}=[\bm{X}\ \tilde{\bm{C}}]$. For each hybrid PC, the score update (sparsity parameter $\gamma_1$) and the loading update (smoothing parameters $\bm{\alpha}$ and sparsity parameters $\gamma_2,\gamma_3$) alternate until convergence, yielding a smooth, locally sparse functional loading $\bm{\psi}_\ell$ and a sparse vector loading $\bm{v}_\ell$. The data are then deflated and the next component is extracted. Tuning parameters are selected as described in Section~\ref{sec:tuning}.}
\label{fig:hpca-flow}
\end{figure}

\paragraph{Computation.}
For a given $\bm{\alpha}$, the matrix $\tilde{\bm{S}}_{\bm{\alpha}}$ is block diagonal with $p$ blocks of sizes $d_j$ and is computed once, at cost $O(\sum_j d_j^3)$. Each iteration of Algorithm~\ref{alg:power} then requires two matrix--vector products with $\bm{Z}$ and one product with $\tilde{\bm{S}}_{\bm{\alpha}}$, that is $O\{n(m+d)+\sum_j d_j^2\}$ operations, and deflation costs $O\{n(m+d)\}$. The cost is therefore linear in $n$ and in the vector dimension $m$.

\paragraph{Convergence.} %
If $\bm{\alpha}$ is the only nonzero tuning parameter, Corollary~\ref{cor:halfsmooth} turns the problem into an unpenalized SVD of the half-smoothed data, and Algorithm~\ref{alg:power} is a power iteration for it. With sparsity penalties the updates are thresholding steps of the kind used in penalized power methods for sparse PCA \citep{spca_shen,allen,zhao2025fsvd}, for which we have no convergence proof; we did not encounter convergence problems in the numerical work reported here.

\subsection[Choosing the tuning parameters]{Choosing the tuning parameters}
\label{sec:tuning}
Each component has $p+3$ tuning parameters: the smoothing parameters $\bm{\alpha}$ and the sparsity levels $\gamma_1$ (scores), $\gamma_2$ (functional coefficients) and $\gamma_3$ (vector loading). A grid search over all of them is impractical, so we proceed in two stages, as \citet{spfca} and \citet{zhao2025fsvd} do for fewer parameters: the sparsity levels are chosen with $\bm{\alpha}=\bm{0}$, and $\bm{\alpha}$ is then chosen with the sparsity levels fixed.

\paragraph{Sparsity levels.} %
Rather than searching over thresholds, we search over the number of entries set to zero. Following \citet{spca_shen}, the \emph{degree of sparsity} $i$ of an update sets its threshold to the $i$th order statistic of the absolute values being thresholded: $|\tilde{\bm{C}}\tilde{\bm{b}}+\bm{X}\bm{v}|_{(i)}$ for $\gamma_1$, $|\bm{G}^{-1/2}\tilde{\bm{S}}_{\bm{\alpha}}\tilde{\bm{C}}^\top\bm{u}|_{(i)}$ for $\gamma_2$ and $|\bm{X}^\top\bm{u}|_{(i)}$ for $\gamma_3$. The candidate sets are then finite and directly interpretable, for example as the number of TFs excluded from a component. The degree of sparsity of the scores is selected by $K$-fold CV in which columns of $\bm{Z}$ are held out (Algorithm~\ref{alg:cv-u}). Given $\gamma_1$, the degree of sparsity of the functional coefficients is selected by $K$-fold CV over rows (Algorithm~\ref{alg:cv-b} in Appendix~\ref{app:algorithms}), and that of the vector loading in the same way. When a more parsimonious fit is preferred, the one-standard-error rule \citep{hastie2009elements} can replace the minimum: the sparsest candidate whose CV error lies within one standard error of the smallest is chosen.

\begin{figure}[!t]
\centering
\begin{algorithm}[H]
\caption{$K$-fold cross-validation for the degree of sparsity of the scores ($\gamma_1$).\label{alg:cv-u}}
\begin{algorithmic}[1]
\State Randomly partition the columns of $\tilde{\bm{C}}$ and of $\bm{X}$ into $K$ groups, $\tilde{\bm{C}}^{1},\ldots,\tilde{\bm{C}}^{K}$ and $\bm{X}^{1},\ldots,\bm{X}^{K}$.
\State For each candidate value $\gamma_1^{(h)}$:
\begin{enumerate}[(a)]
  \item for $k=1,\ldots,K$, let $\tilde{\bm{C}}^{-k}$ and $\bm{X}^{-k}$ omit the $k$th group;
  \item apply Algorithm~\ref{alg:power} to $(\tilde{\bm{C}}^{-k},\bm{X}^{-k})$ with $\bm{\alpha}=\bm{0}$, $\gamma_2=\gamma_3=0$ and $\gamma_1=\gamma_1^{(h)}$ to obtain scores $\bm{u}^{-k}$;
  \item regress the held-out columns on $\bm{u}^{-k}$ to obtain $\bm{b}^{k}$ and $\bm{v}^{k}$;
  \item compute $CV_h=\sum_{k=1}^K\bigl(\Vert\tilde{\bm{C}}^{k}-\bm{u}^{-k}(\bm{b}^{k})^\top\Vert^2+\Vert\bm{X}^{k}-\bm{u}^{-k}(\bm{v}^{k})^\top\Vert^2\bigr)/N_k$, where $N_k$ is the number of entries in the $k$th group.
\end{enumerate}
\State Select the $\gamma_1^{(h)}$ with the smallest $CV_h$ (or apply the one-standard-error rule).
\end{algorithmic}
\end{algorithm}
\end{figure}

\paragraph{Smoothing parameters.} %
With $\bm{u}$ fixed, the update of $\tilde{\bm{v}}$ in~\eqref{eq:matrixform} is a penalized regression of the columns of $\bm{Z}$ on $\bm{u}$. Stack the columns of $\bm{Z}$ into $\bar{\bm{y}}=(\bm{Z}_{\cdot1}^\top,\ldots,\bm{Z}_{\cdot(m+d)}^\top)^\top\in\mathbb{R}^{n(m+d)}$, and let $\bar{\bm{U}}=\diag(\bm{u},\ldots,\bm{u})\in\mathbb{R}^{n(m+d)\times(m+d)}$ and $\bar{\bm{\Omega}}=\Vert\bm{u}\Vert^2(\bm{0}_m\oplus\bm{\Omega}_{\bm{\alpha}})$. The update minimizes
\begin{equation}\label{eq:penls}
\Vert\bar{\bm{y}}-\bar{\bm{U}}\tilde{\bm{v}}\Vert^2+\tilde{\bm{v}}^\top\bar{\bm{\Omega}}\tilde{\bm{v}},
\end{equation}
a ridge-type problem with hat matrix $\bm{H}=\Vert\bm{u}\Vert^{-2}\bar{\bm{U}}\tilde{\bm{S}}\bar{\bm{U}}^\top$ and smoother $\tilde{\bm{S}}=\bm{I}_m\oplus\tilde{\bm{S}}_{\bm{\alpha}}$. Only the functional columns are affected by $\bm{\alpha}$, so these are the columns we leave out, one at a time, as in the leave-one-out scheme of \citet{huang2008functional}; with B-splines, each left-out coefficient column mostly concerns a short stretch of the time axis. The leave-one-out error has a closed form (Lemma~\ref{lem:cv} in Appendix~\ref{app:algorithms}), and averaging its $\bm{\alpha}$-dependent part over the functional columns, with $\Vert\bm{u}\Vert=1$, gives

\begin{align}
CV_{\bm{\alpha}}&=\frac{1}{d}\sum_{j=1}^{p}\sum_{k=1}^{d_j}
\frac{\bigl[\{(\bm{I}-\tilde{\bm{S}}_{\alpha_j})\tilde{\bm{C}}_j^\top\bm{u}\}_k\bigr]^2}{(1-\{\tilde{\bm{S}}_{\alpha_j}\}_{kk})^2},\label{eq:cv}\\
GCV_{\bm{\alpha}}&=\frac{1}{d}\sum_{j=1}^{p}
\frac{\Vert(\bm{I}-\tilde{\bm{S}}_{\alpha_j})\tilde{\bm{C}}_j^\top\bm{u}\Vert^2}{\bigl(1-d_j^{-1}\tr\{\tilde{\bm{S}}_{\alpha_j}\}\bigr)^2},\label{eq:gcv}
\end{align}
where $\tilde{\bm{S}}_{\alpha_j}$ and $\tilde{\bm{C}}_j$ are the blocks of $\tilde{\bm{S}}_{\bm{\alpha}}$ and $\tilde{\bm{C}}$ that belong to the $j$th functional variable. These are the criteria of \citet{zhao2025fsvd} evaluated on the functional block of $\bm{Z}$; the vector part influences $\bm{\alpha}$ only through the scores. If no smoothing is wanted, this stage is omitted, and if no sparsity is wanted, the first stage is.

\subsection[Explained variance]{Explained variance}
\label{sec:variability}
For unpenalized components, the variance explained by the first $r$ components is $\sum_{\ell\le r}\lambda_\ell$, and dividing by $\Vert\bmf{Z}\Vert_{\FF}^2$ gives the proportion (Theorem~\ref{thm:hsvd}(c)). Penalized components are in general neither orthogonal nor associated with orthogonal scores; with only the smoothness penalty and joint extraction the scores remain orthogonal (Corollary~\ref{cor:halfsmooth}), but Algorithm~\ref{alg:power} extracts components sequentially. Adding up the variances of the scores then counts shared variation more than once. Following \citet{spca_shen}, as adapted to functional data by \citet{zhao2025fsvd}, we measure explained variance by projecting each observation onto the span of the estimated loadings, here in the geometry of $\Hy$.

Let $\hat{\mf{v}}_1,\ldots,\hat{\mf{v}}_r$ be the first $r$ estimated hybrid PCs, $\bm{W}=[\langle\hat{\mf{v}}_k,\hat{\mf{v}}_\ell\rangle_{\Hy}]_{k,\ell=1}^r$ their Gram matrix, and
\[
\bmf{Z}^{(r)}=\sum_{\ell=1}^r\tilde{\bm{u}}_\ell\otimes\hat{\mf{v}}_\ell,
\qquad
\tilde{\bm{U}}=[\langle\mf{z}_i,\hat{\mf{v}}_\ell\rangle_{\Hy}]_{i\le n,\ \ell\le r}\;\bm{W}^{-1},
\]
with $\tilde{\bm{u}}_\ell$ the $\ell$th column of $\tilde{\bm{U}}$. The $i$th element of $\bmf{Z}^{(r)}$ is the orthogonal projection, in $\Hy$, of $\mf{z}_i$ onto the span of the estimated PCs, so the vector and functional parts enter with the same weights as in the fit. For unpenalized PCs, $\bmf{Z}^{(r)}$ is the rank-$r$ truncation of~\eqref{eq:hsvd}, and the measure below reduces to $\sum_{\ell\le r}\lambda_\ell$.

\begin{theorem}\label{thm:cpev}
$\Vert\bmf{Z}^{(r)}\Vert_{\FF}^2\le\Vert\bmf{Z}^{(r+1)}\Vert_{\FF}^2\le\Vert\bmf{Z}\Vert_{\FF}^2$.
\end{theorem}

By Theorem~\ref{thm:cpev}, $\Vert\bmf{Z}^{(r)}\Vert_{\FF}^2/\Vert\bmf{Z}\Vert_{\FF}^2$ is a cumulative proportion of explained variance (CPEV) that increases with $r$ and does not exceed one, and the increment $\Vert\bmf{Z}^{(r)}\Vert_{\FF}^2-\Vert\bmf{Z}^{(r-1)}\Vert_{\FF}^2\ge0$ is the variance attributed to the $r$th component. Both are computed from $\bm{Z}=[\bm{X}\ \tilde{\bm{C}}]$ and the stacked loadings $(\bm{v}_\ell^\top,\tilde{\bm{b}}_\ell^\top)^\top$.
\FloatBarrier
\section{Simulation Study}
\label{sec:simulation}

\begin{figure}[!htbp]%
\centering
\begin{subfigure}[t]{0.31\textwidth}\centering\includegraphics[width=\linewidth]{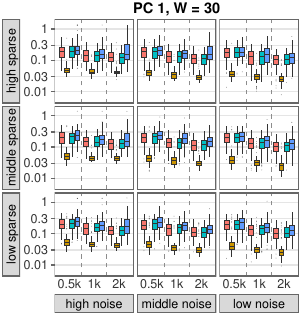}\end{subfigure}\hfill
\begin{subfigure}[t]{0.31\textwidth}\centering\includegraphics[width=\linewidth]{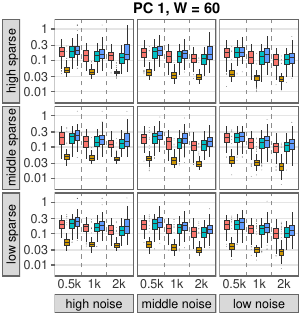}\end{subfigure}\hfill
\begin{subfigure}[t]{0.31\textwidth}\centering\includegraphics[width=\linewidth]{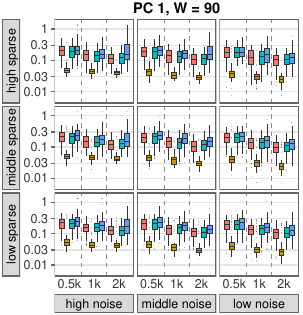}\end{subfigure}

\vspace{0.3cm}
\begin{subfigure}[t]{0.31\textwidth}\centering\includegraphics[width=\linewidth]{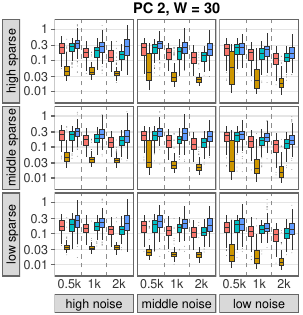}\end{subfigure}\hfill
\begin{subfigure}[t]{0.31\textwidth}\centering\includegraphics[width=\linewidth]{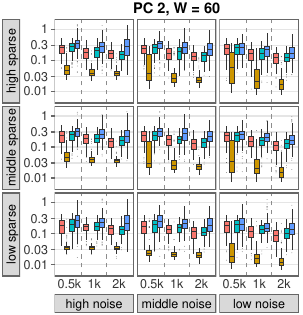}\end{subfigure}\hfill
\begin{subfigure}[t]{0.31\textwidth}\centering\includegraphics[width=\linewidth]{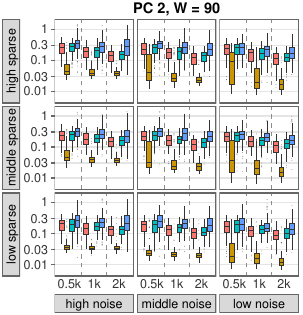}\end{subfigure}

\vspace{0.3cm}
\begin{subfigure}[t]{0.31\textwidth}\centering\includegraphics[width=\linewidth]{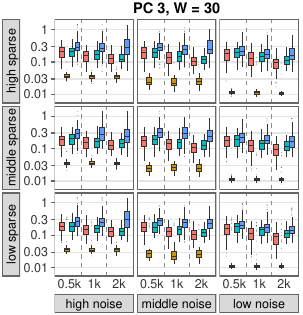}\end{subfigure}\hfill
\begin{subfigure}[t]{0.31\textwidth}\centering\includegraphics[width=\linewidth]{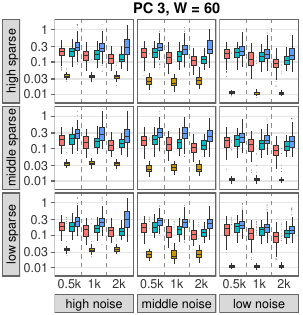}\end{subfigure}\hfill
\begin{subfigure}[t]{0.31\textwidth}\centering\includegraphics[width=\linewidth]{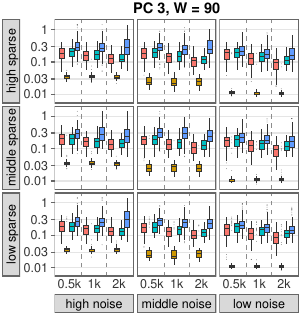}\end{subfigure}

\vspace{0.1cm}
\includegraphics[width=\textwidth]{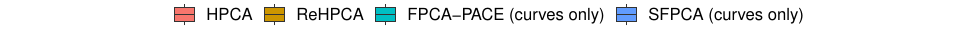}%
\caption{Estimation error $Err(\hat{\psi}_{m'})$ of the functional loadings for the first (top row), second (middle row) and third (bottom row) hybrid PCs, with vector dimension $W=30,60,90$ (left to right). Within each panel, columns correspond to high, middle and low noise, rows to high, middle and low sparsity of the scores, and the horizontal axis to the sample size $N$ ($0.5$k, $1$k, $2$k $=500$, $1000$, $2000$); the vertical axis is on a log scale. HPCA, ReHPCA, FPCA-PACE and SFPCA are compared; each box summarizes $100$ replicates. FPCA-PACE and SFPCA use only the curves, which do not depend on $W$, so their boxes are the same in the three panels of a row.}
\label{fig:sim-psi}
\end{figure}

The simulation addresses three questions. Does regularization improve the estimates of the functional loadings when the scores are sparse? How well does the sparsity penalty on the vector loading recover which scalar variables belong to each component? And how do the answers depend on the sample size, the noise level, the dimension of the vector part and the degree of score sparsity? So that the functional results can be compared with earlier work, the score structure and the three sparsity scenarios are those of the sparse simulation design of \citet{zhao2025fsvd}; the vector part, with block-sparse loadings, is the new element. To avoid confusion between hybrid PCA without and with regularization, we write HPCA for the unregularized method and ReHPCA for its regularized version; the same labels are used in the legend of Figure~\ref{fig:sim-psi}.

\paragraph{Data generation.} Each observation consists of a univariate function ($p=1$) on $[0,1]$ and a vector of dimension $W$ ($m=W$). Observations are generated from a truncated hybrid PC decomposition with three components,
\[
\mf{z}_i=\sum_{m'=1}^{3}\kappa_{m'}\,\rho^{(k)}_{i,m'}\,\mf{v}_{m'}+\bm{\epsilon}_i,\qquad i\in S_k,\ k=1,2,3,
\]
where $\mf{v}_{m'}=(\bm{v}_{m'},\psi_{m'})$ are the true hybrid loadings, $(\kappa_1,\kappa_2,\kappa_3)=(70,65,60)$ are scale factors that set the relative strength of the components, and $\bm{\epsilon}_i$ is Gaussian noise with mean zero and standard deviation $\sigma$, added independently to the value of the curve at each of $200$ equally spaced points of $[0,1]$ and to each entry of the vector.
The scores $\rho^{(k)}_{i,m'}$ are independent $N\bigl(0,(\lambda^{(k)}_{m'})^2\bigr)$, i.e.\ $\lambda^{(k)}_{m'}$ is a standard deviation, with
\[
\bigl[\lambda^{(k)}_{m'}\bigr]_{k,m'=1}^{3}=
\begin{bmatrix}0&0.5&0.9\\0.9&0&0.5\\0.5&0.9&0\end{bmatrix},
\]
so that, as in \citet{zhao2025fsvd}, the $m'$th component is absent from the units in $S_{m'}$ and the scores of each component are sparse. The vector of scores of each component, $(\rho_{1,m'},\ldots,\rho_{N,m'})$, is then scaled to unit Euclidean norm. The units are split into groups $S_1,S_2,S_3$ of sizes $N_1:N_2:N_3$ equal to $5\%:60\%:35\%$ (Scenario~I, low sparsity), $15\%:50\%:35\%$ (Scenario~II, moderate) and $25\%:40\%:35\%$ (Scenario~III, high).

Let $\mathcal{I}_1,\ldots,\mathcal{I}_4$ be the four contiguous subintervals of $[0,1]$ of length $1/4$. The functional loadings are locally supported:
\[
\psi_1(t)\propto\begin{cases}\sin(8\pi t),&t\in\mathcal{I}_1,\\-\sin\{\pi(2t-1)\},&t\in\mathcal{I}_3\cup\mathcal{I}_4,\\0,&\text{otherwise},\end{cases}
\]
\[
\psi_2(t)\propto\sin(4\pi t)\,I(t\in\mathcal{I}_1\cup\mathcal{I}_2),
\quad
\psi_3(t)\propto\sin(8\pi t)\,I(t\in\mathcal{I}_2),
\]
each normalized to unit $L^2$ norm. The supports overlap, but the three functions are orthogonal in $L^2[0,1]$, and so are the true hybrid loadings.
The vector loadings are block sparse: the $W$ coordinates are split into three blocks of length $W/3$, and $\bm{v}_{m'}$ is nonzero only on block $m'$, with entries drawn from $N(5,0.1^2)$, $N(3,0.1^2)$ and $N(1,0.1^2)$ for $m'=1,2,3$, respectively, and then scaled to unit Euclidean norm. The factors varied in the study and their levels are listed in Table~\ref{tab:sim-design}; all combinations were considered. Before fitting, each part is scaled to unit average variance. Each of the $81$ settings is replicated $100$ times.

\begin{table}[!htb]
\centering
\caption{Factors varied in the simulation study.}
\label{tab:sim-design}
\begin{tabular}{lp{0.55\textwidth}}
\toprule
Factor & Levels\\
\midrule
Sample size $N$ & 500, 1000, 2000\\
Vector dimension $W$ & 30, 60, 90\\
Noise level $\sigma$ & 0.1, 0.3, 0.5\\
Score sparsity, $N_1{:}N_2{:}N_3$ & I: 5\%:60\%:35\% (low); II: 15\%:50\%:35\% (moderate); III: 25\%:40\%:35\% (high)\\
Replicates per setting & 100\\
\bottomrule
\end{tabular}
\end{table}

\paragraph{Methods and metrics.} We compare ReHPCA, fitted with Algorithm~\ref{alg:power} and the tuning procedure of Section~\ref{sec:tuning}, with HPCA without sparsity penalties ($\gamma_1=\gamma_2=\gamma_3=0$). In both methods the functional part is represented by $150$ cubic B-splines and the smoothing parameter is selected by GCV from $\{2^{-25},2^{-20},\ldots,2^{5}\}$. ReHPCA uses SCAD thresholding for the scores, the functional loading and the vector loading, with the three degrees of sparsity selected by $50$-fold cross-validation, and uses the weight $\omega$ in~\eqref{eq:hybrid-inner} equal to the ratio of the total norm of the centred vectors to that of the centred curves (between $5.1$ and $10.6$ here), whereas HPCA uses $\omega=1$; Section~S1.4 of the Supplementary Material shows that the weight does not explain the difference between the two.
Accuracy of the functional loadings is measured by $Err(\hat{\psi}_{m'})=\Vert\hat{\psi}_{m'}-\psi_{m'}\Vert_{H}$, after scaling $\hat{\psi}_{m'}$ to unit norm and aligning signs. Recovery of the vector loadings is summarized by the number (and proportion) of correctly identified zero entries (CIZ) and by the misclassification rate $\mathrm{MCR}=1-(\mathrm{CIZ}+\mathrm{CINZ})/W$, where CINZ is the number of correctly identified nonzero entries.

To separate the effect of the hybrid model from that of regularization alone, each part of the data was also analysed on its own. For the curves we used FPCA-PACE, the functional PCA of \citet{PACE} computed with the R package \texttt{MFPCA} \citep{mfpca_package} with $30$ basis functions, and the sparse FPCA (SFPCA) of \citet{spfca}, which sets the eigenfunctions exactly to zero on subintervals and was tuned by its AIC criterion. For the vector part we used PCA and sparse PCA (sPCA), i.e.\ Algorithm~\ref{alg:power} applied to the vector alone, without penalties and with the same SCAD penalties and cross-validation as ReHPCA \citep[in the spirit of][]{spca_shen}. Details, further results and computing times are given in Section~S1 of the Supplementary Material, available at \url{https://github.com/mmadoliat/MHPCA}.

\paragraph{Functional loadings.} Figure~\ref{fig:sim-psi} reports $Err(\hat{\psi}_{m'})$. ReHPCA has the smallest errors in every panel: over all settings its median error is $0.037$, $0.029$ and $0.026$ for the three PCs, against $0.145$, $0.157$ and $0.139$ for HPCA, and it has the smaller error than HPCA in $99.0\%$ of the $24{,}300$ paired comparisons (replicate $\times$ PC). FPCA-PACE performs like HPCA (median errors $0.149$, $0.168$, $0.151$), and SFPCA, which regularizes the curves alone, is less accurate than both ($0.174$, $0.230$, $0.235$); ReHPCA has the smaller error than each of the two curves-only methods in at least $99.0\%$ of the comparisons. The errors of HPCA and of the curves-only methods decrease with $N$, whereas those of ReHPCA depend mainly on the noise level (median $0.018$, $0.028$ and $0.038$ for $\sigma=0.1$, $0.3$ and $0.5$) and change little with $N$, $W$ and the sparsity of the scores. The exception is the second PC at $N=500$, where $24.8\%$ of the ReHPCA fits have an error above $0.08$, which produces the long boxes in the middle row of Figure~\ref{fig:sim-psi}.

\paragraph{Vector loadings.} Table~\ref{tab:sim-vector} summarizes recovery of the vector loadings for $N=1000$. For the first PC, the proportion of correctly identified zeros ranges from 89.30\% to 98.08\% across settings. For the second and third PCs, it ranges from 92.00\% to 98.08\% and from 87.10\% to 97.08\%, respectively.
All nonzero entries were identified in every fit, so the misclassified entries are zero entries that were not set to zero. The proportion of correctly identified zeros increases with $W$ (on average $91.3\%$, $93.9\%$ and $95.7\%$ for $W=30$, $60$ and $90$) and depends little on $\sigma$ and on the sparsity of the scores. Part of the shortfall is due to the candidate degrees of sparsity, which do not include the true number of zeros $2W/3$: without setting a nonzero entry to zero, at most $95.0\%$, $97.5\%$ and $98.3\%$ of the zeros can be identified, and this maximum was reached in $93.8\%$ of the fits. Sparse PCA of the vector part alone recovers the zero entries about equally well (on average $93.8\%$ against $93.6\%$ for ReHPCA; per row the difference is between $-3.0$ and $2.0$ percentage points), so the hybrid fit costs nothing in the vector part.

\begin{table}[!htb]
\centering
\setlength{\tabcolsep}{2.5pt}
\resizebox{\linewidth}{!}{%
\begin{tabular}{lll*{3}{cccc}}
  \hline
  & & & \multicolumn{4}{c}{PC 1} & \multicolumn{4}{c}{PC 2} & \multicolumn{4}{c}{PC 3} \\
  \cmidrule(lr){4-7} \cmidrule(lr){8-11} \cmidrule(lr){12-15}
  & & & \multicolumn{2}{c}{ReHPCA} & \multicolumn{2}{c}{sPCA} & \multicolumn{2}{c}{ReHPCA} & \multicolumn{2}{c}{sPCA} & \multicolumn{2}{c}{ReHPCA} & \multicolumn{2}{c}{sPCA} \\
  \cmidrule(lr){4-5} \cmidrule(lr){6-7} \cmidrule(lr){8-9} \cmidrule(lr){10-11} \cmidrule(lr){12-13} \cmidrule(lr){14-15}
  $W$ & $\sigma$ & Sparse & CIZ (\%) & MCR & CIZ & MCR & CIZ (\%) & MCR & CIZ & MCR & CIZ (\%) & MCR & CIZ & MCR \\
\hline
 &  & low & 17.91 (89.55) & 6.97 & 89.05 & 7.30 & 18.71 (93.55) & 4.30 & 94.50 & 3.67 & 17.42 (87.10) & 8.60 & 87.05 & 8.63 \\
 & 0.1 & middle & 17.96 (89.80) & 6.80 & 88.60 & 7.60 & 18.60 (93.00) & 4.67 & 93.00 & 4.67 & 17.85 (89.25) & 7.17 & 89.50 & 7.00 \\
 &  & high & 18.50 (92.50) & 5.00 & 91.50 & 5.67 & 18.40 (92.00) & 5.33 & 93.25 & 4.50 & 17.85 (89.25) & 7.17 & 91.50 & 5.67 \\
 \cline{2-15}
 &  & low & 18.11 (90.55) & 6.30 & 89.30 & 7.13 & 18.80 (94.00) & 4.00 & 94.50 & 3.67 & 17.86 (89.30) & 7.13 & 88.50 & 7.67 \\
30 & 0.3 & middle & 18.11 (90.55) & 6.30 & 90.55 & 6.30 & 18.65 (93.25) & 4.50 & 93.00 & 4.67 & 18.26 (91.30) & 5.80 & 92.25 & 5.17 \\
 &  & high & 18.40 (92.00) & 5.33 & 91.00 & 6.00 & 18.45 (92.25) & 5.17 & 92.75 & 4.83 & 18.35 (91.75) & 5.50 & 92.75 & 4.83 \\
 \cline{2-15}
 &  & low & 17.86 (89.30) & 7.13 & 90.00 & 6.67 & 18.70 (93.50) & 4.33 & 94.50 & 3.67 & 17.95 (89.75) & 6.83 & 90.00 & 6.67 \\
 & 0.5 & middle & 18.02 (90.10) & 6.60 & 89.85 & 6.77 & 18.55 (92.75) & 4.83 & 92.00 & 5.33 & 18.36 (91.80) & 5.47 & 92.25 & 5.17 \\
 &  & high & 18.35 (91.75) & 5.50 & 91.25 & 5.83 & 18.55 (92.75) & 4.83 & 93.00 & 4.67 & 18.40 (92.00) & 5.33 & 92.75 & 4.83 \\
\hline
 &  & low & 36.21 (90.53) & 6.32 & 90.27 & 6.48 & 38.80 (97.00) & 2.00 & 97.00 & 2.00 & 36.31 (90.78) & 6.15 & 90.53 & 6.32 \\
 & 0.1 & middle & 36.51 (91.27) & 5.82 & 93.50 & 4.33 & 37.80 (94.50) & 3.67 & 95.50 & 3.00 & 36.10 (90.25) & 6.50 & 90.50 & 6.33 \\
 &  & high & 37.70 (94.25) & 3.83 & 94.50 & 3.67 & 38.20 (95.50) & 3.00 & 95.00 & 3.33 & 37.01 (92.52) & 4.98 & 94.25 & 3.83 \\
 \cline{2-15}
 &  & low & 36.71 (91.78) & 5.48 & 91.53 & 5.65 & 38.80 (97.00) & 2.00 & 96.75 & 2.17 & 36.61 (91.53) & 5.65 & 92.25 & 5.17 \\
60 & 0.3 & middle & 36.71 (91.78) & 5.48 & 94.75 & 3.50 & 37.60 (94.00) & 4.00 & 95.75 & 2.83 & 37.00 (92.50) & 5.00 & 94.25 & 3.83 \\
 &  & high & 37.90 (94.75) & 3.50 & 95.75 & 2.83 & 38.70 (96.75) & 2.17 & 97.00 & 2.00 & 37.81 (94.53) & 3.65 & 94.77 & 3.48 \\
 \cline{2-15}
 &  & low & 36.80 (92.00) & 5.33 & 92.75 & 4.83 & 38.80 (97.00) & 2.00 & 97.00 & 2.00 & 37.00 (92.50) & 5.00 & 93.75 & 4.17 \\
 & 0.5 & middle & 37.90 (94.75) & 3.50 & 95.25 & 3.17 & 38.00 (95.00) & 3.33 & 96.25 & 2.50 & 38.40 (96.00) & 2.67 & 95.50 & 3.00 \\
 &  & high & 38.10 (95.25) & 3.17 & 96.25 & 2.50 & 38.50 (96.25) & 2.50 & 96.25 & 2.50 & 38.20 (95.50) & 3.00 & 95.53 & 2.98 \\
\hline
 &  & low & 55.26 (92.10) & 5.27 & 92.60 & 4.93 & 58.70 (97.83) & 1.44 & 97.83 & 1.44 & 55.11 (91.85) & 5.43 & 92.10 & 5.27 \\
 & 0.1 & middle & 56.30 (93.83) & 4.11 & 92.87 & 4.76 & 58.40 (97.33) & 1.78 & 95.83 & 2.78 & 57.35 (95.58) & 2.94 & 93.85 & 4.10 \\
 &  & high & 57.95 (96.58) & 2.28 & 95.33 & 3.11 & 58.10 (96.83) & 2.11 & 94.83 & 3.44 & 57.50 (95.83) & 2.78 & 94.08 & 3.94 \\
 \cline{2-15}
 &  & low & 55.41 (92.35) & 5.10 & 95.08 & 3.28 & 58.70 (97.83) & 1.44 & 98.33 & 1.11 & 55.40 (92.33) & 5.11 & 95.08 & 3.28 \\
90 & 0.3 & middle & 56.61 (94.35) & 3.77 & 94.60 & 3.60 & 58.10 (96.83) & 2.11 & 95.83 & 2.78 & 57.35 (95.58) & 2.94 & 95.60 & 2.93 \\
 &  & high & 58.10 (96.83) & 2.11 & 95.33 & 3.11 & 57.80 (96.33) & 2.44 & 95.58 & 2.94 & 57.95 (96.58) & 2.28 & 96.83 & 2.11 \\
 \cline{2-15}
 &  & low & 56.90 (94.83) & 3.44 & 94.83 & 3.44 & 58.85 (98.08) & 1.28 & 98.08 & 1.28 & 57.20 (95.33) & 3.11 & 94.58 & 3.61 \\
 & 0.5 & middle & 57.20 (95.33) & 3.11 & 95.10 & 3.27 & 58.25 (97.08) & 1.94 & 97.33 & 1.78 & 57.65 (96.08) & 2.61 & 95.83 & 2.78 \\
 &  & high & 58.85 (98.08) & 1.28 & 97.58 & 1.61 & 57.65 (96.08) & 2.61 & 94.58 & 3.61 & 58.25 (97.08) & 1.94 & 96.83 & 2.11 \\
\hline
\end{tabular}}
\caption{Recovery of the vector loadings for $N=1000$ (100 replicates per row): average number (and proportion) of correctly identified zero entries (CIZ) and average misclassification rate (MCR) of ReHPCA for the first three hybrid PCs, by vector dimension $W$, noise level $\sigma$ and sparsity of the scores (low, middle, high: Scenarios I, II, III). The vector loading $\bm{v}_{m'}$ has $2W/3$ zero entries. For comparison, sPCA gives the proportion of correctly identified zeros and the MCR of sparse PCA of the vector part alone. All proportions and MCR are in percent. Both methods retained every nonzero entry in every fit.}
\label{tab:sim-vector}
\end{table}
\FloatBarrier
\section{Analysis of the yeast cell-cycle data}
\label{sec:realdata}

\paragraph{Data.} We return to the yeast data of Section~\ref{sec:example}: for each of $n=542$ genes, an expression profile observed at 18 time points over $[0,119]$ minutes and the binding scores of 106 TFs. The five phase classes of \citet{spellman1998comprehensive} (Figure~\ref{fig:raw}) are not used in the fits; they serve only to interpret the components.

\paragraph{Implementation.} Each expression profile was represented by 16 cubic B-spline basis functions on $[0,119]$ minutes, and the curves and the 106 TF binding scores were centered. The binding scores were used on their original scale. The singular values of the centered $542\times18$ expression matrix decrease sharply up to the fourth: the first four account for 29.6\%, 23.2\%, 18.9\% and 9.4\% of the variation and the fifth for 3.8\%, so we retain $r=4$ components. The weight $\omega$ of Section~\ref{sec:omega} was set to equate the total variation of the two parts,
\[
\omega=\frac{\sum_{i=1}^n\Vert\bm{x}_i-\bar{\bm{x}}\Vert^2}{\sum_{i=1}^n\Vert\bm{y}_i-\bar{\bm{y}}\Vert_{\HH}^2}=\frac{10390.5}{15115.4}=0.687,
\]
and implemented by multiplying the curves by $\omega^{1/2}$; after this scaling each part carries half of the total variation of the hybrid data. Components were extracted sequentially (Algorithm~\ref{alg:power}) with the roughness penalty and soft-thresholding sparsity penalties on the scores, the B-spline coefficients of the functional loading and the TF loadings, so each component has its own tuning parameters. The smoothing parameter ($p=1$) was searched over $\alpha=2^{i}$, $i=-10,\ldots,1$, and selected by GCV. The degrees of sparsity were searched over all admissible values, $\{0,\ldots,541\}$ for the scores, $\{0,\ldots,15\}$ for the B-spline coefficients and $\{0,\ldots,105\}$ for the TF loadings, and selected by 10-fold CV with the one-standard-error rule of Section~\ref{sec:tuning}. With the minimum-CV rule the selected sparsity levels varied much more between random fold assignments (Supplementary Material, Section~S2.2, available at \url{https://github.com/mmadoliat/MHPCA}). We call this fit HPCA. For comparison we also fitted, on the same scaled data, the unregularized hybrid PCA ($\alpha=0$, no sparsity) and a smooth fit with the roughness penalty only (same grid and GCV, no sparsity), in the spirit of \citet{zhao2025fsvd}.

Table~\ref{tab:yeast-hpca} lists the selected tuning parameters. GCV chose the largest value on the grid, $\alpha=2$, for all four components, both in HPCA and in the smooth fit. On a 119-minute interval this penalty is mild: the corresponding smoother has 15.6 effective degrees of freedom out of 16, so the smoothness of the loadings comes mainly from the basis (Supplementary Material, Section~S2.1). The selected degrees of sparsity are $(58,300,380,442)$ for the scores, $(3,1,0,2)$ for the B-spline coefficients and $(31,11,36,35)$ for the TF loadings. A degree of sparsity is the number of entries set to zero, so the four components retain 75, 95, 70 and 71 of the 106 TFs. With the explained variance of Section~\ref{sec:variability}, the four components explain 16.2\%, 12.1\%, 8.7\% and 6.9\% of the variation of the hybrid data, 43.9\% in total, against 44.7\% for the first four unregularized components, so the penalties cost little in fit. The complete fit, including the cross-validation searches, took 20 minutes on a single processor core.

\begin{table}[!t]
\centering
\caption{HPCA of the yeast data: selected tuning parameters and summaries of the four components. Validated TFs are the 21 cell-cycle TFs listed by \citet{wang2007group}; $P$-values (in parentheses) are hypergeometric upper-tail probabilities for drawing at least that many of the 21 among the selected TFs (or among the 10 TFs with the largest $|v_{\ell j}|$) at random from the 106. Phase $\eta^2$ is the proportion of variance of the scores explained by the five Spellman phase classes (536 labelled genes). PVE is the explained variance of each component and CPEV the cumulative proportion of explained variance of Section~\ref{sec:variability}; the first four unregularized components have CPEV 44.7\%.}
\label{tab:yeast-hpca}
\small
\begin{tabular}{lrrrr}
\hline
 & PC1 & PC2 & PC3 & PC4\\
\hline
Smoothing parameter $\alpha$ & 2 & 2 & 2 & 2\\
Scores set to zero (of 542) & 58 & 300 & 380 & 442\\
B-spline coefficients set to zero (of 16) & 3 & 1 & 0 & 2\\
TFs selected (of 106) & 75 & 95 & 70 & 71\\
Validated TFs selected (of 21) & 16 (0.37) & 21 (0.08) & 18 (0.03) & 16 (0.23)\\
Validated TFs among the 10 largest $|v_{\ell j}|$ & 4 (0.11) & 6 (0.004) & 6 (0.004) & 2 (0.63)\\
Phase $\eta^2$ of the scores & 0.48 & 0.32 & 0.03 & 0.02\\
PVE (\%) & 16.2 & 12.1 & 8.7 & 6.9\\
CPEV (\%) & 16.2 & 28.3 & 36.9 & 43.9\\
Share of $\Vert\mf{v}_\ell\Vert^2_{\Hy}$ in the TF part (\%) & 5.0 & 10.0 & 2.4 & 64.9\\
\hline
\end{tabular}
\end{table}

\begin{figure}[!t]
\centering
\includegraphics[width=\textwidth]{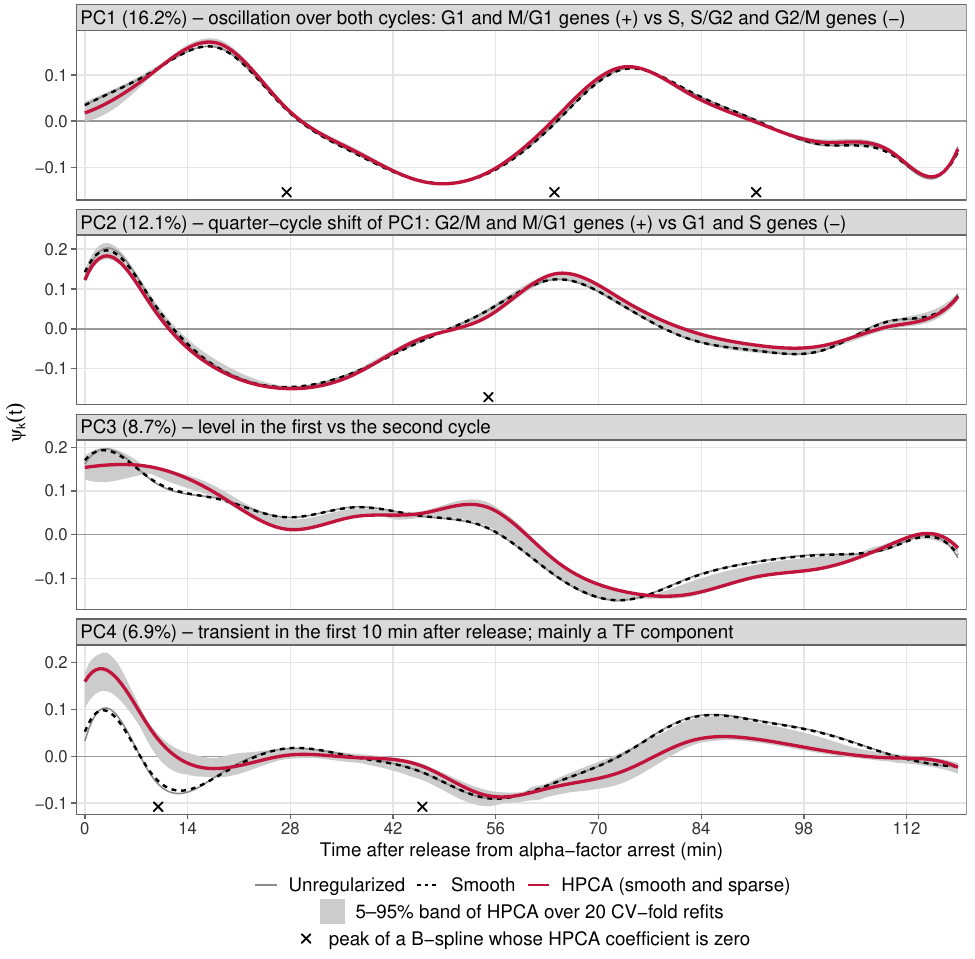}
\caption{Functional parts $\psi_\ell(t)$ of the four hybrid PCs of the yeast data: unregularized hybrid PCA (grey; it is hidden by the smooth fit), the fit with the roughness penalty only (dashed) and HPCA with roughness and sparsity penalties (red). The grey band is the pointwise 5--95\% range of HPCA over 20 refits with other random assignments to CV folds (signs aligned). Crosses mark the peaks of the B-spline basis functions whose HPCA coefficient is zero. Panel titles give the explained variance of the HPCA component (Section~\ref{sec:variability}) and summarize which phase classes have positive and negative scores.}
\label{fig:yeast-loadings}
\end{figure}

\begin{figure}[!t]
\centering
\includegraphics[width=\textwidth]{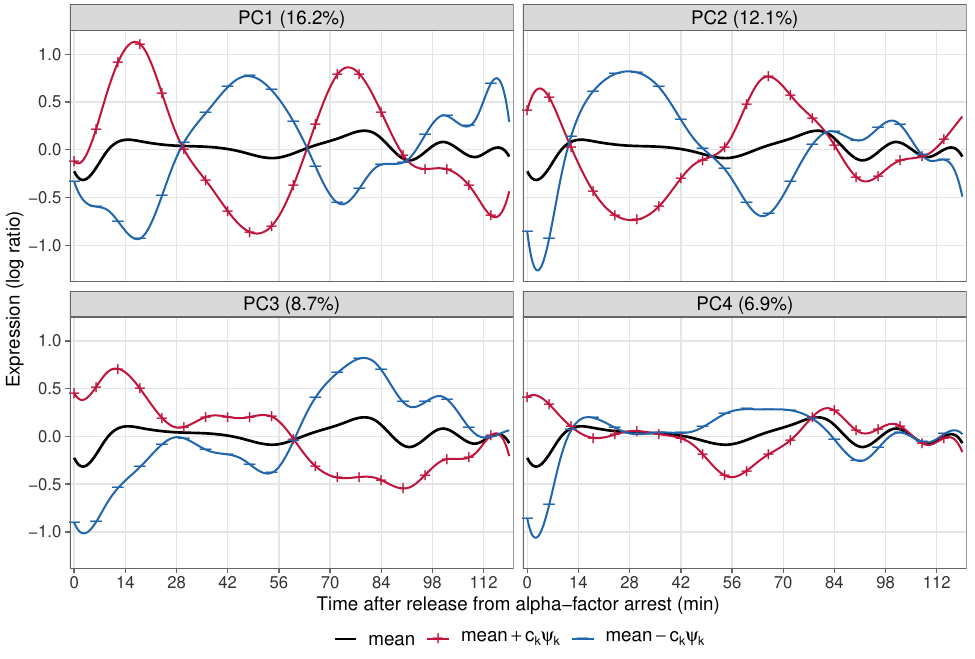}
\caption{Mean expression curve (black) and the mean plus (red, $+$) and minus (blue, $-$) $c_\ell\,\omega^{-1/2}\psi_\ell(t)$ for the four HPCA components, on the log-ratio scale of the data. Here $c_\ell$ is twice the standard deviation of the scores $\langle\mf{z}_i,\hat{\mf{v}}_\ell\rangle_{\Hy}$: $c_\ell=4.98$, $4.31$, $3.65$ and $3.32$; the factor $\omega^{-1/2}=1.21$ undoes the scaling of the curves. Panel titles give the explained variance.}
\label{fig:yeast-meanpm}
\end{figure}

\paragraph{Hybrid PCs.} Figure~\ref{fig:yeast-loadings} shows the functional parts $\bm{\psi}_\ell$ of the four components for the three fits, together with the pointwise 5--95\% range of HPCA refits under 20 other random fold assignments. The unregularized and smooth fits are indistinguishable (correlation at least 0.998 for every component), which again shows that $\alpha=2$ hardly smooths. HPCA agrees with them for the first two components (correlations 0.997 and 0.991) and departs from them mainly where its scores are sparse: in the third component (0.95) and above all in the fourth (0.73), whose scores are zero for 442 of the 542 genes. The first two functional loadings oscillate over both cell cycles and are shifted by about a quarter of a cycle relative to each other: the first peaks at 17 and 74 minutes and has troughs at 49 and 115 minutes, the second peaks at 3 and 65 minutes and has its trough at 28 minutes. The third contrasts the level of expression in the first cycle with that in the second, and the fourth is concentrated in the first 10 minutes after release from arrest. Figure~\ref{fig:yeast-meanpm} shows the same components as perturbations of the mean expression curve on the original log-ratio scale. The two leading components add or remove a periodic program of 1.5 to 2 log-ratio units from peak to trough, whereas the third raises the first cycle and lowers the second, and the fourth acts mainly in the first 10 minutes.

The refits show that the functional loadings are stable. Their absolute correlation with the loadings of the main fit was at least 0.996 and 0.989 for the first two components, and its median was 0.99 for the third and fourth; the 5--95\% bands are correspondingly narrow for the first two components and wider for the third and fourth. The coefficient sparsity has little visible effect. Since no four consecutive B-spline coefficients are zero, no functional loading vanishes on an interval: the zeroed coefficients (crosses in Figure~\ref{fig:yeast-loadings}) only flatten the loading near the corresponding basis functions. The functional parts of the first three components are close to the eigenfunctions of the expression curves alone (correlations 0.98, 0.96 and 0.90), so balancing the two parts by $\omega$ preserves the temporal patterns of the curves while attaching a TF loading to each pattern. The fourth component is different: 65\% of its squared norm lies in the TF part, and it is largely a binding-score component.

\begin{figure}[!t]
\centering
\includegraphics[width=\textwidth]{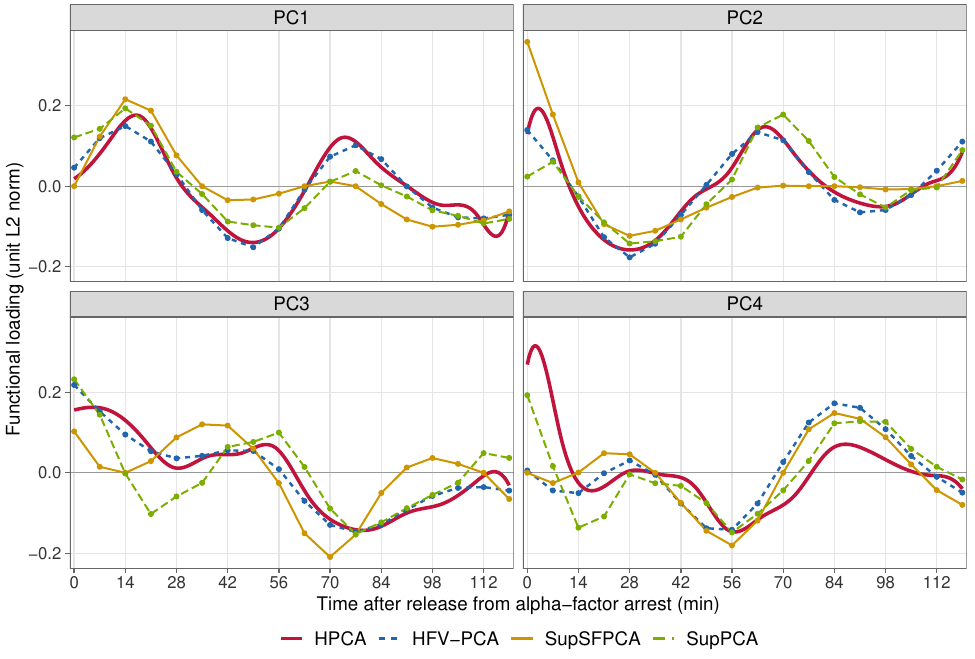}
\caption{Functional loadings of the first four components of the yeast data estimated by HPCA, HFV-PCA, SupSFPCA and SupPCA, scaled to unit $L^2$ norm on $[0,119]$ and with signs aligned to HPCA. HFV-PCA, SupSFPCA and SupPCA are evaluated at the 18 observation times (points). HFV-PCA was re-implemented following \citet{jang2021principal} (five functional principal components of the curves, PACE; \citealp{PACE}) with the weight $\omega$ of HPCA; SupSFPCA and SupPCA were fitted with the R package SuperPCA \citep{superpca_package} with default tuning, the expression curves as primary data and the TF binding scores as supervision.}
\label{fig:yeast-pcs}
\end{figure}

Figure~\ref{fig:yeast-pcs} compares the HPCA functional loadings with those of HFV-PCA \citep{jang2021principal}, SupSFPCA \citep{li2016supervised} and SupPCA, the supervised SVD of \citet{li2016supsvd}. HFV-PCA is unsupervised and unregularized; it computes the hybrid components from the leading functional principal components of the curves and the vector part. SupSFPCA and SupPCA decompose the expression curves with the TF binding scores as supervision. All loadings are scaled to unit $L^2$ norm, so the comparison concerns shape only. HFV-PCA gives almost the same curves as HPCA for the first three components (correlations 0.98, 0.97 and 0.97 at the 18 observation times), as expected from Section~\ref{sec:hfsvd}, since without penalties both target the eigen-elements of the hybrid covariance operator. Its fourth component differs (0.39), as does the unregularized hybrid PCA in Figure~\ref{fig:yeast-loadings}, because the fourth HPCA component is shaped by its score sparsity. For the first two components the four methods agree on the timing of the main peaks and troughs. The supervised methods differ more from HPCA (correlations 0.69 to 0.88 for the first two components), and SupSFPCA, which also sets 2 to 4 of the 18 loadings of each component to zero, nearly removes the second-cycle peak of the first two components.

\paragraph{Selected transcription factors.} The TF parts of the four components are summarized in Table~\ref{tab:yeast-hpca} and shown for the leading TFs in Section~S2.4 of the Supplementary Material (Figure~S2.4). The selected sets are large (70 to 95 TFs), so their overlap with the 21 cell-cycle TFs compiled by \citet{wang2007group} is only a weak test: 16, 21, 18 and 16 of the 21 are selected by the four components, which exceeds what a random selection of the same size would give at the 5\% level only for the third component (hypergeometric $P=0.37$, $0.08$, $0.03$ and $0.23$). The ordering of the loadings is more informative. Among the 10 TFs with the largest absolute loadings, 6 are validated TFs in the second and in the third component ($P=0.004$ each), and the leading TFs form the known regulatory modules of the cycle \citep{simon2001serial}. In the first component Fkh2, Ndd1 and Fkh1, which with Mcm1 activate G2/M genes, have negative loadings, whereas Swi5, an activator of M/G1 genes, has a positive loading. This matches the signs of the scores of the corresponding phase classes. In the second component the G1/S activators Swi6, Swi4 and Mbp1, which form the SBF and MBF complexes, and the MBF-associated Stb1 have negative loadings and Swi5 and Mcm1 positive ones, again in agreement with the phase classes of the genes with negative and positive scores. The third component loads on Swi5, Swi4, Swi6, Mbp1 and Ace2. The largest loadings of the fourth component (Yap5, Rgm1, Gat3, Rap1) do not involve validated TFs, consistent with its weak association with cell-cycle phase.

\begin{figure}[!t]
\centering
\includegraphics[width=\textwidth]{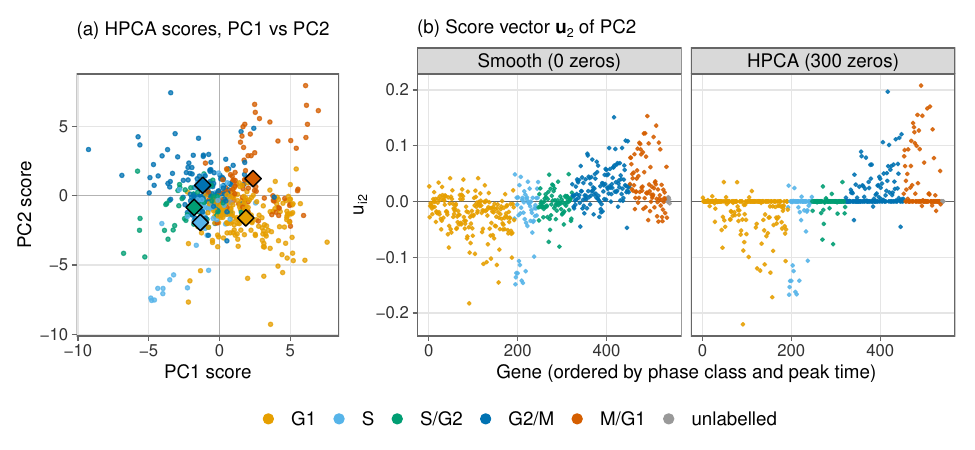}
\caption{Scores of the yeast genes. (a)~First two HPCA scores $\langle\mf{z}_i,\hat{\mf{v}}_\ell\rangle_{\Hy}$, colored by Spellman phase class (6 unlabelled genes in grey); diamonds are class means. (b)~Entries $u_{i2}$ of the score vector $\bm{u}_2$ of the second component (unit norm) for the smooth fit and for HPCA, with genes ordered by phase class and, within a class, by Spellman's peak time. HPCA sets 300 of the 542 scores exactly to zero.}
\label{fig:yeast-scores}
\end{figure}

\paragraph{Scores and clustering.} In the plane of the first two scores the means of the five phase classes lie in cell-cycle order around the origin (Figure~\ref{fig:yeast-scores}a), at angles of $-41^\circ$ (G1), $-125^\circ$ (S), $-155^\circ$ (S/G2), $148^\circ$ (G2/M) and $27^\circ$ (M/G1), although the phase labels were not used in the fit. The phase classes explain 48\% and 32\% of the variance of the first two scores, but only 3\% and 2\% of the third and fourth, which describe synchronization effects rather than cell-cycle phase.

Figure~\ref{fig:yeast-scores}b shows the effect of score sparsity for the second component, the sparsest component that is associated with phase: its scores are zero for 300 of the 542 genes, and the third and fourth components, which are sparser, carry little phase information. With genes ordered by phase class and by Spellman's peak time, the smooth fit gives a score to every gene, while HPCA keeps the large negative scores of the G1 and S genes and the large positive scores of the late G2/M and M/G1 genes and sets the small scores in between to zero. Among the retained genes the HPCA scores correlate 0.96 with those of the smooth fit, so the penalty removes genes rather than reordering them. The zeroed genes are those with weak expression changes: the median range of the expression profiles is 1.07 among the 300 genes with zero score and 1.82 among the others.

To examine gene-level heterogeneity we applied $k$-means clustering with $k=5$ (100 random starts) to the four scores of the 542 genes, following \citet{zhao2004functional} and \citet{li2016supervised}. Three small clusters contain genes with large, phase-specific oscillations (Supplementary Material, Section~S2.5, Figure~S2.5): 17 genes of which 59\% are S-phase genes, 23 genes of which 74\% are M/G1 genes, and 80 genes of which 80\% are G1 genes. The two large clusters, of 195 and 227 genes, contain genes whose oscillations are weak in this experiment (mean-profile ranges 0.7 and 0.5, against 1.5 to 2.9 for the small clusters). They divide the cycle roughly in half: the first is mostly S/G2 and G2/M genes and the second mostly G1 and M/G1 genes. Because $k$-means separates genes by amplitude as well as by phase, agreement with the five Spellman classes is moderate (adjusted Rand index 0.13, \citealp{hubert1985comparing}). This is about the same as for $k$-means applied directly to the expression curves (0.12). The average silhouette width \citep{rousseeuw1987silhouettes} is low for every $k$ between 2 and 10 (0.23 to 0.30, largest at $k=4$; Supplementary Material, Figure~S2.6), so the scores do not fall into well-separated groups, and we keep $k=5$ to match the number of phase classes.

\paragraph{Summary.} The four HPCA components describe the cell cycle in a way that can be read directly. The first two are periodic temporal patterns a quarter-cycle apart, they order the phase classes around the cycle without using the labels, and their leading TFs are the known G2/M (Fkh1/2, Ndd1, Mcm1), M/G1 (Swi5, Ace2) and G1/S (SBF, MBF) regulators. The third and fourth components describe the release from arrest rather than the cycle. The roughness penalty had little to do in these data, because 16 B-splines already give smooth curves; the gain in interpretability comes from sparsity, chiefly in the scores, which confines each component to the genes that follow its pattern, at a cost of 0.8 percentage points of explained variance.
\FloatBarrier
\section{Discussion}
\label{sec:discussion}

Hybrid PCA is most useful when its components can be read in scientific terms. The method proposed here works toward that by computing the components from the SVD of the hybrid data operator, which allows the scores, the vector loadings and the functional loadings to be penalized separately. A fitted component then describes a smooth, possibly localized temporal pattern, a limited set of scalar variables and the units that carry the pattern. Without penalties nothing changes relative to HFV-PCA \citep{jang2021principal}: the components are the eigen-elements of the sample hybrid covariance operator. In the yeast application the first two components order the genes by cell-cycle phase without using the phase labels, and the TFs with the largest loadings are the known regulators of the corresponding phases.

Relative to the functional SVD framework of \citet{zhao2025fsvd}, the vector block brings two new ingredients. The sparsity penalty on the vector loading turns each component into a variable-selection device for the scalar measurements, and the weight $\omega$ makes explicit a modelling decision that is implicit whenever two data types are analysed together: how much the curves count relative to the scalars.

Several questions remain open. Our results are algebraic and concern the sample; consistency of the penalized estimators, and convergence of Algorithm~\ref{alg:power} when sparsity penalties are active, have not been established.
The components depend on $\omega$. We used the value that equates the total variation of the two parts. In the yeast data the functional loadings were essentially unchanged when $\omega$ was doubled or quadrupled, but at $\omega/4$ the binding scores dominated the first two components (Supplementary Material, Section~S2.3, available at \url{https://github.com/mmadoliat/MHPCA}). A data-driven choice of $\omega$ remains open.
Each curve is represented through basis coefficients, which presumes reasonably dense functional observations; when curves are observed at few irregular time points, the conditional-expectation estimation used by HFV-PCA \citep{PACE,jang2021principal} is a better starting point. Components are extracted one at a time, and a joint algorithm with shared tuning parameters would reduce computation when many components are needed. Finally, the theory covers several functional variables observed on different domains ($p>1$), but this case is not illustrated here.

\bigskip

\section*{Supplementary Material}
The Supplementary Material accompanying this article contains the following. Section~S1 complements the simulation study of Section~\ref{sec:simulation}: it shows the estimates for one data set, the recovery of the zero scores, a comparison with methods that analyse only the curves or only the vectors, the effect of the weight $\omega$ and the computing times. Section~S2 gives additional results for the yeast data of Section~\ref{sec:realdata}: the selection of the smoothing and sparsity parameters and its sensitivity to the assignment of cross-validation folds, the sensitivity of the components to $\omega$, the transcription factor loadings and the clusters of genes. Sections~S3 and~S4 apply the method to a second data set; the data and the results are described there. The Supplementary Material is available at \url{https://github.com/mmadoliat/MHPCA} (file \texttt{inst/paper/supplementary\_material.pdf}).

\section*{Code Availability}
The proposed method is implemented in the R package \texttt{MHPCA}, which is publicly available at \url{https://github.com/mmadoliat/MHPCA}. Its function \texttt{Mhpca()} implements Algorithm~\ref{alg:power} together with the tuning procedures of Section~\ref{sec:tuning}. The folder \texttt{inst/paper} of the same repository contains the scripts used for the simulation study and the data analyses of this article and of the Supplementary Material, including those that prepare the data, and describes how to rerun them.

\section*{Data Availability}
The data analysed in this article are publicly available. The yeast expression profiles are from the $\alpha$-factor synchronization experiment of \citet{spellman1998comprehensive}, and the transcription factor binding scores are from the ChIP--chip experiments of \citet{lee2002transcriptional}. The 542 genes used in Sections~\ref{sec:example} and~\ref{sec:realdata} are provided as the data set \texttt{yeast} in the R package \texttt{spls}, which accompanies \citet{chun2010sparse} and is available on CRAN. The sources of the second data set, analysed in the Supplementary Material, are given there.

\clearpage
\pagenumbering{arabic}
\renewcommand*{\thepage}{A\arabic{page}}
\appendix
\renewcommand{\thesection}{\Alph{section}}
\setcounter{equation}{0}
\renewcommand\theequation{\Alph{section}.\arabic{equation}}
\setcounter{figure}{0}
\renewcommand\thefigure{\Alph{section}.\arabic{figure}}
{\centering \section*{APPENDIX}}

\section{Proofs}
\label{app:proofs}

Proposition~\ref{prop:adjoint} and Theorem~\ref{thm:hsvd} restate, for the hybrid space, results that \citet{zhao2025fsvd} prove for $\HH$ (their Propositions~1--3, Theorems~1--3 and Corollary~1). Their arguments use only that the observations lie in a separable Hilbert space and that the data operator has finite rank, so they carry over with $\HH$ replaced by $\Hy$; the existence of the SVD for a finite-rank operator between Hilbert spaces is also shown in \citet[Theorem~1]{haghbin2021functional}. We give the step in which the weight $\omega$ enters, and full proofs of the results that are specific to the hybrid setting.

\begin{proof}[Proof of Proposition~\ref{prop:adjoint}]
Let $\bm{s}\in\mathbb{R}^n$ and $\mf{a}=(\bm{a},\bm{\eta})\in\Hy$. By linearity and~\eqref{eq:hybrid-inner},
\[
\langle\bmf{Z}\bm{s},\mf{a}\rangle_{\Hy}=\sum_{i=1}^n s_i\bigl(\bm{x}_i^\top\bm{a}+\omega\langle\bm{y}_i,\bm{\eta}\rangle_{\HH}\bigr)
=\sum_{i=1}^n s_i\langle\mf{z}_i,\mf{a}\rangle_{\Hy}=\langle\bm{s},\bmf{Z}^*\mf{a}\rangle_{\mathbb{R}^n},
\]
which is the adjoint relation. Boundedness follows from $\Vert\bmf{Z}\bm{s}\Vert_{\Hy}\le\Vert\bm{s}\Vert\,(\sum_i\Vert\mf{z}_i\Vert_{\Hy}^2)^{1/2}$ by the Cauchy--Schwarz inequality.

For $\mf{h}\in\Hy$, $(\bmf{Z}\circ\bmf{Z}^*)\mf{h}=\bmf{Z}\bigl(\langle\mf{z}_1,\mf{h}\rangle_{\Hy},\ldots,\langle\mf{z}_n,\mf{h}\rangle_{\Hy}\bigr)^\top=\sum_{i=1}^n\langle\mf{z}_i,\mf{h}\rangle_{\Hy}\mf{z}_i=\sum_{i=1}^n(\mf{z}_i\otimes\mf{z}_i)\mf{h}=(n-1)\widehat{\bmc{C}}_{\mf{Z}}\mf{h}$, since the sample is centered. The range of $\bmf{Z}$ is $\spa\{\mf{z}_i\}_{i=1}^n$, of dimension $L\le n$; finite-rank operators are compact and bounded.
\end{proof}

\begin{proof}[Proof of Lemma~\ref{lem:threshold}]
Take $\omega=1$ (Section~\ref{sec:omega}). Since $\bm{u}\otimes\mf{v}=[u_i\mf{v}]_{i=1}^n$, we have $\langle\bmf{Z},\bm{u}\otimes\mf{v}\rangle_{\FF}=\sum_iu_iw_i$ and $\Vert\bm{u}\otimes\mf{v}\Vert_{\FF}^2=\bm{u}^\top\bm{u}\,\Vert\mf{v}\Vert_{\Hy}^2$. The squared norm in~\eqref{eq:penalized} plus the roughness term therefore equals $\Vert\bmf{Z}\Vert_{\FF}^2-2\sum_iu_iw_i+\bm{u}^\top\bm{u}\,\Vert\mf{v}\Vert_{\bm{\alpha}}^2$, and $\Vert\mf{v}\Vert_{\bm{\alpha}}=1$. The penalties on $\bm{\psi}$ and $\bm{v}$ do not involve $\bm{u}$. Up to a constant, the criterion is thus $\sum_{i=1}^n\{u_i^2-2u_iw_i+p_{\gamma_1}(|u_i|)\}$, a sum of univariate problems whose minimizers are the thresholding rules $h_{\gamma_1}(w_i)$ \citep[Lemma~2]{spca_shen}.
\end{proof}

\begin{proof}[Proof of Corollary~\ref{cor:halfsmooth}]
Write $\bmf{S}=\bmf{S}_{\bm{\alpha}}$ and take $\omega=1$. The operator $\bmf{S}$ is self-adjoint and invertible, so $\langle\mf{z}_i,\mf{v}\rangle_{\Hy}=\langle\mf{z}_i,\bmf{S}\tilde{\mf{v}}\rangle_{\Hy}=\langle\bmf{S}\mf{z}_i,\tilde{\mf{v}}\rangle_{\Hy}$ for each $i$, and hence $\langle\bmf{Z},\bm{u}\otimes\mf{v}\rangle_{\FF}=\langle\tilde{\bmf{Z}},\bm{u}\otimes\tilde{\mf{v}}\rangle_{\FF}$. By Lemma~4.1 of \citet{ReMFPCA}, $\Vert\mathbfcal{S}_{\bm{\alpha}}^{-1}\bm{\psi}\Vert_{\HH}^2=\Vert\bm{\psi}\Vert_{\bm{\alpha}}^2$, so $\Vert\tilde{\mf{v}}\Vert_{\Hy}^2=\Vert\mf{v}\Vert_{\bm{\alpha}}^2$, and the squared norm of the rank-one term plus the roughness penalty is $\bm{u}^\top\bm{u}\,\Vert\mf{v}\Vert_{\bm{\alpha}}^2=\Vert\bm{u}\otimes\tilde{\mf{v}}\Vert_{\FF}^2$. Expanding the square in~\eqref{eq:penalized} with $\gamma_1=\gamma_2=\gamma_3=0$ and using these two identities,
\[
\Vert\bmf{Z}\Vert_{\FF}^2-2\langle\tilde{\bmf{Z}},\bm{u}\otimes\tilde{\mf{v}}\rangle_{\FF}+\Vert\bm{u}\otimes\tilde{\mf{v}}\Vert_{\FF}^2
=\Vert\bmf{Z}\Vert_{\FF}^2-\Vert\tilde{\bmf{Z}}\Vert_{\FF}^2+\Vert\tilde{\bmf{Z}}-\bm{u}\otimes\tilde{\mf{v}}\Vert_{\FF}^2 .
\]
\end{proof}

\begin{proof}[Proof of Theorem~\ref{thm:cpev}]
Assume $\bm{W}$ is invertible and let $P_r$ be the orthogonal projector of $\Hy$ onto $\mathcal{V}_r=\spa\{\hat{\mf{v}}_1,\ldots,\hat{\mf{v}}_r\}$. The $i$th row of $\tilde{\bm{U}}$ solves the normal equations for the least-squares approximation of $\mf{z}_i$ by elements of $\mathcal{V}_r$, so the $i$th element of $\bmf{Z}^{(r)}$ is $P_r\mf{z}_i$. Because $\mathcal{V}_r\subseteq\mathcal{V}_{r+1}$, $P_r=P_rP_{r+1}$, and projections do not increase norms, $\Vert P_r\mf{z}_i\Vert_{\Hy}\le\Vert P_{r+1}\mf{z}_i\Vert_{\Hy}\le\Vert\mf{z}_i\Vert_{\Hy}$. Squaring and summing over $i$ gives the claim, since $\Vert\bmf{Z}^{(r)}\Vert_{\FF}^2=\sum_i\Vert P_r\mf{z}_i\Vert_{\Hy}^2$.
\end{proof}

\section{Additional Algorithmic Details}
\label{app:algorithms}

This appendix gives the leave-one-out identity behind~\eqref{eq:cv}--\eqref{eq:gcv} and the CV procedure for the sparsity level of the functional coefficients.

\begin{lemma}\label{lem:cv}
Let $\hat{\tilde{v}}_{j}$ be the $j$th element of the minimizer of~\eqref{eq:penls}, let $\hat{\tilde{v}}^{(-j)}_{j}$ be the corresponding element when the $j$th column of $\bm{Z}$ is left out, $j=m+1,\ldots,m+d$, and let $\lambda^*_j=\{\tilde{\bm{S}}\}_{jj}/\Vert\bm{u}\Vert^2$. Then
\[
\Vert\hat{\tilde{v}}^{(-j)}_{j}\bm{u}-\bm{Z}_{\cdot j}\Vert^2
=\bm{Z}_{\cdot j}^\top\bm{Z}_{\cdot j}-\frac{(\bm{Z}_{\cdot j}^\top\bm{u})^2}{\Vert\bm{u}\Vert^2}
+\frac{\bigl(\Vert\bm{u}\Vert\hat{\tilde{v}}_{j}-\bm{Z}_{\cdot j}^\top\bm{u}/\Vert\bm{u}\Vert\bigr)^2}{(1-\lambda^*_j\Vert\bm{u}\Vert^2)^2}.
\]
\end{lemma}

\begin{proof}
For fixed $\bm{u}$ the hat matrix of~\eqref{eq:penls} is $\bm{H}=\Vert\bm{u}\Vert^{-2}\bar{\bm{U}}\tilde{\bm{S}}\bar{\bm{U}}^\top$, so its $j$th diagonal block, of size $n\times n$, is $\lambda^*_j\bm{u}\bm{u}^\top$. Lemma~2 of \citet{zhao2025fsvd}, which follows Lemma~1 of \citet{huang2008functional}, derives the stated identity from this block form alone, by applying the Woodbury identity to $(\bm{I}-\lambda^*_j\bm{u}\bm{u}^\top)^{-1}$. Since $\tilde{\bm{S}}=\bm{I}_m\oplus\tilde{\bm{S}}_{\bm{\alpha}}$ gives the same block form for every functional column $j=m+1,\ldots,m+d$, the argument applies without change.
\end{proof}

\paragraph{Cross-validation for the functional sparsity level.} Algorithm~\ref{alg:cv-b} selects the degree of sparsity of the functional loading coefficients, given $\gamma_1$ from Algorithm~\ref{alg:cv-u}. 

\begin{algorithm}[H]
\caption{$K$-fold cross-validation for the degree of sparsity of the functional loading ($\gamma_2$).\label{alg:cv-b}}
\begin{algorithmic}[1]
\State Randomly partition the rows of $\bm{Z}=[\bm{X}\ \tilde{\bm{C}}]$ into $K$ groups $\bm{Z}^{1},\ldots,\bm{Z}^{K}$.
\State For each candidate value $\gamma_2^{(h)}$:
\begin{enumerate}[(a)]
  \item for $k=1,\ldots,K$, let $\bm{Z}^{-k}$ omit the $k$th group;
  \item apply Algorithm~\ref{alg:power} to $\bm{Z}^{-k}$ with $\bm{\alpha}=\bm{0}$, $\gamma_1=\hat{\gamma}_1$, $\gamma_2=\gamma_2^{(h)}$ and $\gamma_3=0$ to obtain the loading $\tilde{\bm{v}}^{-k}$;
  \item project $\bm{Z}^{k}$ onto $\tilde{\bm{v}}^{-k}$ to obtain scores $\bm{u}^{k}$;
  \item compute $CV_h=\sum_{k=1}^K\Vert\bm{Z}^{k}-\bm{u}^{k}(\tilde{\bm{v}}^{-k})^\top\Vert^2/N_k$.
\end{enumerate}
\State Select the $\gamma_2^{(h)}$ with the smallest $CV_h$ (or apply the one-standard-error rule).
\end{algorithmic}
\end{algorithm}

\paragraph{Several components with common smoothing parameters.} Chapter~4 of the source dissertation states Lemma~\ref{lem:cv} for $l$ components with scores $\bm{u}^{(1)},\ldots,\bm{u}^{(l)}$ and common $\bm{\alpha}$; the leave-one-out error then becomes
\[
\Bigl\Vert\sum_{i=1}^{l}\bm{u}^{(i)}\hat{\tilde{v}}^{(-j)}_{j,i}-\bm{Z}_{\cdot j}\Bigr\Vert^2
=\bm{Z}_{\cdot j}^\top\bm{Z}_{\cdot j}-\sum_{i=1}^{l}\frac{(\bm{Z}_{\cdot j}^\top\bm{u}^{(i)})^2}{\Vert\bm{u}^{(i)}\Vert^2}
+\sum_{i=1}^{l}\frac{\bigl(\Vert\bm{u}^{(i)}\Vert\hat{\tilde{v}}_{j,i}-\bm{Z}_{\cdot j}^\top\bm{u}^{(i)}/\Vert\bm{u}^{(i)}\Vert\bigr)^2}{(1-\lambda^{*(i)}_j\Vert\bm{u}^{(i)}\Vert^2)^2},
\]
with $\lambda_j^{*(i)}=\{\tilde{\bm{S}}\}_{jj}/\Vert\bm{u}^{(i)}\Vert^2$, which is the analogue of the joint criterion in \citet{zhao2025fsvd}.

\end{document}